\pdfoutput=1
\documentclass[10pt, logo, copyright]{nvidiatechreport}

\usepackage[numbers]{natbib}

\usepackage{algorithm}
\usepackage{algpseudocode}
\usepackage{booktabs} 
\usepackage{pifont}   
\usepackage{graphicx}
\usepackage{array}
\usepackage{xcolor}
\usepackage{arydshln}
\usepackage{subcaption}
\usepackage{xcolor}
\usepackage{wrapfig}

\usepackage[most]{tcolorbox}
\usepackage{listingsutf8}
\usepackage{upquote}

\definecolor{promptbg}{HTML}{F9F6F2}
\definecolor{promptframe}{HTML}{D4C4B0}
\definecolor{promptaccent}{HTML}{5A4A3A}

\lstdefinestyle{promptstyle}{
    basicstyle=\ttfamily\footnotesize,
    columns=fullflexible,
    backgroundcolor=\color{promptbg},
    breaklines=true,
    breakatwhitespace=false,
    breakindent=0pt,
    breakautoindent=false,
    keepspaces=true,
    numbers=none,
    showspaces=false,
    showstringspaces=false,
    showtabs=false,
    tabsize=4,
    aboveskip=0pt,
    belowskip=0pt,
    upquote=true,
    literate=
        {°}{{\ensuremath{^\circ}}}1
        {’}{{'}}1
        {‘}{{'}}1
        {“}{{"}}1
        {”}{{"}}1
        {–}{{-}}1
        {—}{{---}}3
}

\newtcblisting{prompt}[1]{
    enhanced,
    breakable,
    listing only,
    listing options={style=promptstyle},
    colback=promptbg,
    colframe=promptframe,
    boxrule=0.5pt,
    arc=3mm,
    outer arc=3mm,
    left=5mm,
    right=5mm,
    top=4mm,
    bottom=4mm,
    before skip=5mm,
    after skip=4mm,
    shadow={1.5mm}{-1.5mm}{0mm}{black!8},
    attach boxed title to top left={
        yshift=-3mm,
        xshift=5mm
    },
    boxed title style={
        colback=white,
        colframe=promptframe,
        arc=2mm,
        outer arc=2mm,
        boxrule=0.5pt,
        left=2mm,
        right=2mm,
        top=1mm,
        bottom=1mm
    },
    fonttitle=\normalsize,
    coltitle=promptaccent,
    title={#1}
}

\title{End-to-End Test-Time Training for Object Navigation}

\author[1]{Xinhao Li\textsuperscript{\ensuremath{\dagger}}}
\author[2]{Hanrong Ye}
\author[2]{Yukang Chen}
\author[2]{Pavlo Molchanov}
\author[2]{Jan Kautz}
\author[2]{Sifei Liu}

\affil[1]{University of California San Diego}
\affil[2]{NVIDIA}

\begin{abstract}
We study object navigation from the perspective of continual learning at test time, where a robot operates in a single unseen environment revealed upon deployment and receives tasks sequentially in an online stream. DAgger, an interactive imitation learning method, has become an important means of providing corrective learning signals, with recent general-purpose agents further showing promise for its automation. However, the scarcity of DAgger corrections available at test time remains a key challenge. To investigate continual learning under such sparse supervision, we assume only minimal correction upon a failed task, perform Test-Time Training~(TTT) via online DAgger fine-tuning, and aim to generalize to unseen future tasks. To improve effectively from sparse corrective signals, we formulate an End-to-End Test-Time Training~(TTT-E2E) framework for object navigation, which optimizes the initialization of the policy for learning at test time by meta-learning over simulated task streams at training time. Extensive experiments on standard object navigation benchmarks demonstrate the effectiveness of our method: using corrective labels on no more than 5\% of actions, it significantly outperforms carefully tuned online fine-tuning baselines and performs competitively against prior methods that use larger models, more training data, or additional sensor inputs while keeping policy weights frozen at test time. These results provide a proof of concept for continual learning with TTT in embodied visual navigation.
\end{abstract}

\begin{document}
\maketitle

\let\originalcopyrightext\copyrightext
\renewcommand{\copyrightext}{%
    \footerfont
    \textsuperscript{\ensuremath{\dagger}}\,%
    Work done during an internship at NVIDIA.\\
    Code is available at \url{https://github.com/NVlabs/TTT-E2E-Nav}.\\
    \originalcopyrightext
}

\section{Introduction}
The conventional paradigm for adapting large vision-language models for visual navigation~\cite{navillm,navid,navila,uninavid,streamvln,correctnav,hydranav,intentnav} mainly consists of two stages: large-scale behavior cloning~(BC) and deploying the policy with its weights frozen. Despite the promise of this paradigm, the prohibitive cost of collecting high-quality expert demonstrations significantly limits the quality, quantity, and diversity of the training data, making generalization to unseen environments challenging~\cite{habitatweb,pirlnav,navid,navila,streamvln}. Further, the deployed policy cannot make any improvement, even after it sees and accumulates experience in the target environment, since its weights remain fixed.

Numerous prior works attempt to address these limitations. To overcome the scarcity of BC data, standard DAgger fine-tuning~\cite{dagger,vlnce,streamvln,difnav,correctnav,hydranav} performs extensive on-policy rollouts, collects expert corrections, and fine-tunes the policy on the resulting trajectories. Though effective, it essentially shares the same dilemma as BC, owing to the high cost of obtaining broad coverage of rollouts and expert corrections. To acquire scene-specific knowledge while keeping weights frozen, recent works explore agentic memory frameworks~\cite{evolvenav,asena}. However, because their memory scope, format, and update rules rely on pre-defined heuristics, it remains unclear whether they yield consistent improvement as diverse experiences accumulate in a novel environment. Moreover, since the underlying policy remains static, these frameworks typically need to invoke external agent calls frequently to read and write memory, incurring substantial cost and latency.

We believe that the above limitations are partly connected to the conventional perspective of object navigation, in which the policy weights are frozen and the task episodes are sampled i.i.d. from distinct test scenes. Though valuable, it may differ from typical real-world use and impose unnecessary constraints.

To bridge this gap, we formulate object navigation as continual learning at test time, where a robot operates in a single unseen environment revealed upon deployment and receives tasks sequentially in an online stream. DAgger~\cite{fleetdagger,hgdagger,thriftydagger,ensembledagger,dagger}, an interactive imitation learning method, provides a natural mechanism for supplying corrective feedback, with recent general-purpose coding agents~\cite{asena} further showing promise for automating such supervision. However, under sequential task execution, corrective feedback available at test time is inherently sparse, which remains a key challenge. We therefore investigate whether a policy can learn on-the-fly from minimal DAgger corrections provided only upon task failure, and generalize those updates to unseen future tasks in the same environment.

Given this setting, it seems straightforward to perform Test-Time Training~(TTT) via naive online DAgger fine-tuning. However, we find that even with a strong optimizer and a carefully tuned learning rate, standard online fine-tuning struggles to improve reliably due to the extreme scarcity of test-time supervision. End-to-End Test-Time Training~(TTT-E2E)~\cite{ttt_e2e}, which optimizes the model's initialization for learning at test time via meta-learning, has shown strong potential as a scalable approach to continual learning over long contexts. Inspired by this idea, we formulate an end-to-end test-time training framework for object navigation. Unlike standard BC, which treats task trajectories as i.i.d. samples, we simulate a task stream by concatenating multiple expert trajectories from the same scene into one sequence for training. During meta-training, the outer loop first simulates a rollout by predicting actions for the current task using the current policy weights, while the inner loop then simulates TTT by taking multiple gradient steps on the expert trajectory, generating the new weights used by the outer loop for the next task. The outer-loop loss is averaged over many independent training sequences, and we optimize it with respect to the shared initialization for TTT.

Experiments on MP3D, HM3D-v1, and HM3D-v2 validate our approach. With DAgger corrections on no more than 5\% of actions, TTT-E2E significantly outperforms both carefully tuned online fine-tuning baselines and frozen policies given additional training-time compute, while performing competitively against prior methods with frozen weights that use larger models, more training data, or additional sensor inputs. Further analyses show that TTT-E2E retains past knowledge, transfers its learned gains to unseen tasks---within and across scenes---without further supervision, and incurs only modest training and inference overhead. Together, these findings provide a proof of concept for continual learning with TTT in embodied visual navigation.

\section{Method}

\subsection{Setup}
We study object navigation in a continual learning setting, in which a
pre-trained policy operates in a single target environment where task episodes
arrive in a stream.

Let $E$ denote a distribution of environments, where $e \sim E$ is a sampled environment. Let $D^e = \{D^e_t\}_{t=1}^T$ denote a stream of $T$ task episodes arriving sequentially in $e$. Each task $D^e_t$ is specified by a tuple consisting of a target object category and an initial observation---$D^e_t = (g^{e,t}, o^{e,t}_1)$. Let $\tau^e_t = \{(o^{e,t}_i, a^{e,t}_i)\}_{i=1}^{n_t}$ denote a trajectory for task $D^e_t$, where $o^{e,t}_i$ and $a^{e,t}_i$ denote the observation and action at step $i$, and $n_t$ denotes the total number of steps. 

Let $P_{\pi}(\cdot \mid D^e_t, e)$ denote the trajectory distribution induced by rolling out a policy $\pi$ on task $D^e_t$ in environment $e$. Under behavior cloning at training time, each task episode in the dataset comes with a successful trajectory provided by an expert, $\tau^e_t \sim P_{\pi_{\text{expert}}}(\cdot \mid D^e_t, e)$. At test time, the policy $\pi_\theta$ rolls out each trajectory $\tau^e_t \sim P_{\pi_\theta}(\cdot \mid D^e_t, e)$ as each task arrives.

At test time, we assume only minimal DAgger corrections upon a failed rollout. Such corrective signals arrive sparsely online, requiring the policy to learn on-the-fly and generalize to unseen future tasks.

\subsection{TTT via online DAgger fine-tuning}
In this section, we first describe how TTT is performed at test time via online DAgger fine-tuning under our problem setup. To simplify notation, we omit the environment index $e$ and leave goal conditioning implicit.

Algorithm~\ref{alg:online-dagger} summarizes the overall process. At task $D_t$, the policy rolls out $\tau_t$ using its latest weights $\theta_{t-1}$. If the rollout succeeds, the policy simply moves on to the next task. If it fails (e.g., stopping at the wrong object or timing out due to stagnation), the expert supplies sparse DAgger corrections, yielding a corrected trajectory $\tilde{\tau}_t$. Let $\mathcal{C}_t$ be the set of step indices in $\tilde{\tau}_t$ whose action labels were supplied by the expert. We define the loss mask vector $m_t \in \{0, 1\}^{|\tilde{\tau}_t|}$ with entries
\begin{equation}
    m_i^t = \mathbf{1}\{i \in \mathcal{C}_t\},
    \label{eq:dagger-mask}
\end{equation}
such that only actions from DAgger are used as supervision. Unlike standard training-time DAgger fine-tuning, where a mini-batch consists of many trajectories, we only have a single trajectory from the current task. Therefore, as shown in Algorithm~\ref{alg:trajectory-sgd}, we partition the trajectory into mini-batches of $b$ action steps and perform multiple gradient steps with learning rate $\eta$, similar to TTT-E2E in language modeling, which uses mini-batches of tokens within a single sequence at test time.

\begin{algorithm}[t]
\caption{Test-Time Training via Online DAgger}
\label{alg:online-dagger}
\small
\begin{algorithmic}[1]
\Require Initial weights $\theta_0$, task stream $\{D_t\}_{t=1}^T$,
         TTT mini-batch size $b$, TTT learning rate $\eta$
\For{$t = 1,\ldots,T$}
    \State $\tau_t \sim P_{\pi_{\theta_{t-1}}}(\cdot \mid D_t)$
    \State $\theta \gets \theta_{t-1}$
    \If{$\tau_t$ fails task $D_t$}
        \State $\tilde{\tau}_t,m_t \gets$ \Call{DAgger}{$D_t,\tau_t$}
        \State $\theta \gets$
               \Call{TrajectorySGD}{$\tilde{\tau}_t,m_t,\eta,b,\theta$}
    \EndIf
    \State $\theta_t \gets \theta$
\EndFor
\end{algorithmic}
\end{algorithm}

\begin{algorithm}[t]
\caption{Mini-Batch SGD on One Trajectory}
\label{alg:trajectory-sgd}
\small
\begin{algorithmic}[1]
\Function{TrajectorySGD}{$\tau,m,\eta,b,\theta$}
    \State $n \gets |\tau|$
    \For{$k = 1,\ldots,\lceil n/b \rceil$}
        \State $B_k \gets \{(k-1)b+1,\ldots,\min(kb,n)\}$
        \State $c_k \gets \sum_{i \in B_k} m_i$
        \If{$c_k > 0$}
            \State $\ell_k(\theta) = \frac{1}{c_k} \sum_{i \in B_k} m_i\,
                \mathrm{CE}\bigl(\pi_\theta(\cdot \mid o_i),a_i\bigr)$
            \State $\theta \gets \theta - \eta\nabla_\theta\ell_k(\theta)$
        \EndIf
    \EndFor
    \State \Return $\theta$
\EndFunction
\end{algorithmic}
\end{algorithm}

\subsection{Learning to (learn at test time)}
Naively applying online DAgger fine-tuning as TTT to a behavior-cloned policy proves ineffective and brittle: it struggles to make rapid, consistent improvements due to data scarcity and requires a careful learning-rate sweep~(see Sec.~\ref{sec:e2e-vs-non-e2d}). We believe this challenge stems from a subtle train-test mismatch: standard BC optimizes direct action-prediction loss rather than the loss after TTT, so TTT is not optimized end-to-end at training time and has no guarantee of effectiveness at test time.

In this section, we describe how to enable TTT-E2E on a navigation policy using the same data and objective as standard BC, with two simple modifications: a modified data sampler and teacher-forced TTT.

Specifically, we randomly sample multiple expert trajectories from the same scene and concatenate them into a single sequence $\mathcal{S}=\{\tau_t\}_{t=1}^T$. Each sequence is treated as a simulated test stream on which we perform both action prediction and TTT. Concretely, given a weight initialization $\theta_0$, the loss on one sequence $\mathcal{S}$ is:
\begin{equation}\label{eq:outer-loss}
\begin{aligned}
\mathcal{L}(\theta_0;\mathcal{S}) &= \frac{1}{T}\sum_{t=1}^T\mathcal{L}_t(\theta_{t-1};\tau_t)\\
    &=\frac{1}{T}\sum_{t=1}^T\frac{1}{n_t}\sum_{i=1}^{n_t}\mathrm{CE}\bigl(\pi(o^t_i;\theta_{t-1}),a^t_i\bigr),
\end{aligned}
\end{equation}
where
\begin{equation}\label{eq:traj-sgd}
    \theta_t \gets
    \text{\textsc{TrajectorySGD}}\bigl(
        \tau_t, \mathbf{1}_{|\tau_t|}, \eta, b, \theta_{t-1}
    \bigr).
\end{equation}

Unlike conventional BC, where trajectories are sampled i.i.d.\ and all action predictions use the same $\theta_0$, this loss closely simulates how TTT is performed at test time. Concretely, Eq.~\ref{eq:outer-loss} simulates a rollout for each task in the stream by predicting actions with the current weights, while Eq.~\ref{eq:traj-sgd} simulates TTT by taking multiple SGD steps on an expert demonstration, producing updated weights that transfer learned behaviors to subsequent tasks.

One detail worth noting is that we set the loss mask for TTT to all ones at training time, similar to \textit{teacher forcing}. The intuition behind this choice is two-fold. First, it is reasonable to assume that all actions in the expert demonstration contain valuable information, similar to the DAgger actions provided by the expert at test time. Second, it increases the number of simulated TTT gradient steps, potentially facilitating generalization at test time when TTT is performed over an extended period.

To obtain a $\theta_0$ that leads to strong performance after TTT, we minimize this loss averaged over sequences from the training dataset by taking its gradient $\nabla_{\theta_0}\mathcal{L}$ with respect to $\theta_0$. In meta-learning, gradient steps on $\mathcal{L}$ are called the outer loop, while those on $\ell_k$ form the inner loop. Since the inner loop contains gradient steps, computing the exact gradient $\nabla_{\theta_0}\mathcal{L}$, as in MAML, requires second-order derivatives (gradients through gradients), which is costly in both computation and memory. In this paper, we instead adopt a first-order approximation similar to FOMAML, as detailed in Sec.~\ref{sec:method_efficient_train}.

\begin{figure*}[t]
    \centering
    \includegraphics[width=0.98\textwidth]{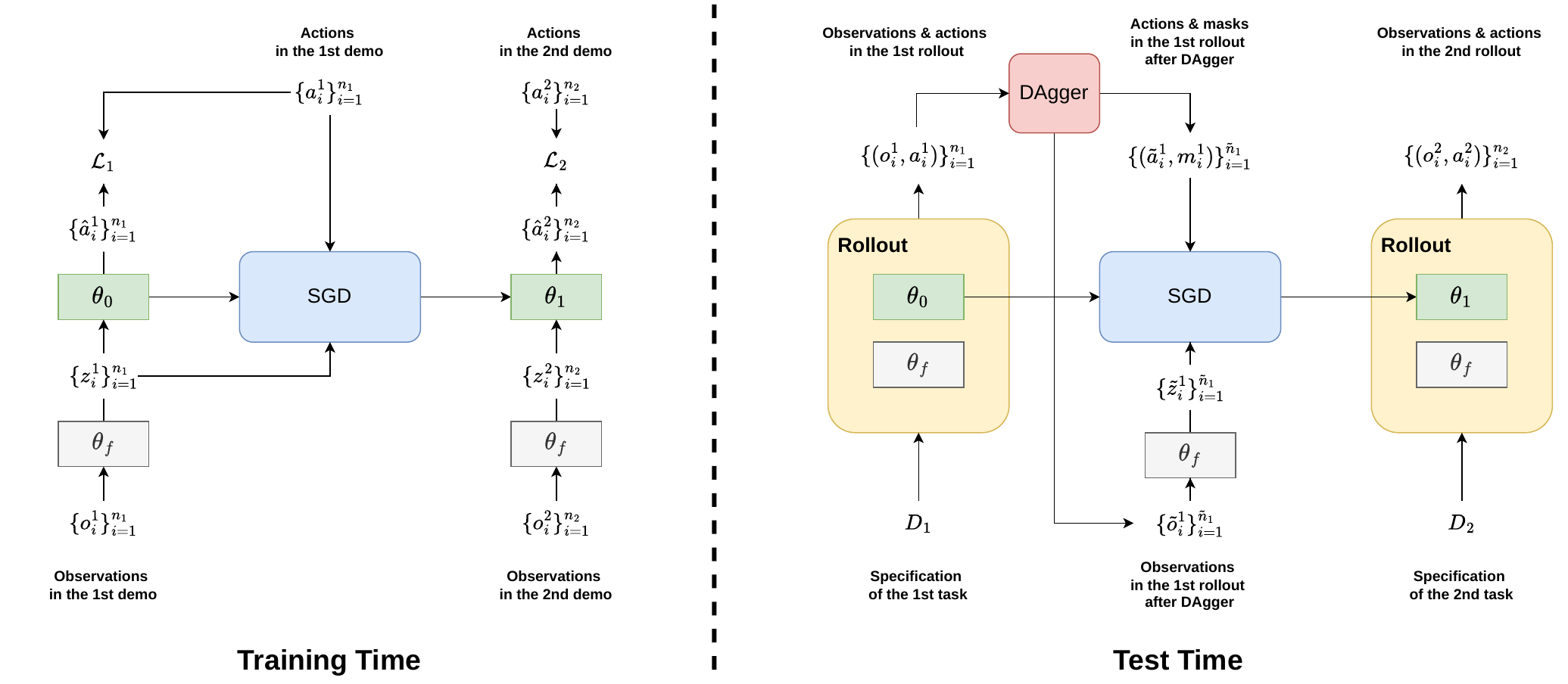}
    \vspace{-5pt}
    \caption{A high-level illustration of our method at training time and test time with an example stream of two tasks. $\theta_f$ denotes the parameters of the vision encoder and the first $3/4$ transformer blocks, which are fixed in the inner loop and at test time. $\theta_0$ denotes the initialization of fast weights in the last $1/4$ transformer blocks~(other parameters in these blocks are omitted for clarity). $z$ denotes the input activations of the first fast-weight block, which can be cached for the inner loop SGD steps at training time to skip redundant computation. $\mathcal{L}$ denotes the outer-loop loss used for training $\theta_f$ and $\theta_0$ at training time.}
    \label{fig:high-level}
    \vspace{-5pt}
\end{figure*}

\subsection{Integration with modern VLMs}
So far we have only discussed the test-time and training-time algorithms of TTT-E2E for a general navigation policy $\pi$ parameterized by $\theta$ without any specific instantiation. Yet an increasingly important paradigm today leverages a large Vision-Language Model~(VLM) with a modern transformer architecture for navigation, thanks to their strong foundational capability in vision and language understanding. Therefore, it is important to see how our framework could integrate naturally with a modern VLM, which we will discuss in this section. Fig.~\ref{fig:high-level} provides a high-level illustration of our method.

\subsubsection{Architecture}\label{sec:architecture}
\textbf{Pre-trained transformer-based VLM.} Built on large pre-trained transformer architectures, frontier VLMs are widely adopted as the initialization for strong navigation policies. Following prior works~\cite{hydranav,compassnav,streamvln,internnav2025}, we experiment with Qwen2.5-VL-3B~\cite{qwen25vl}, a strong pre-trained VLM with a standard transformer architecture. Unlike the general framework where $\pi$ predicts actions based solely on the current observation, we follow prior streaming VLMs~\cite{streamvln,efficientvln} by conditioning the VLM on a sliding window of recent frame-action history; specifically, we retain the 8 most recent frame-action pairs alongside the current frame within the attention window, without incurring significant latency. At every episode boundary---during both training and test-time evaluation---we clear the KV-cache so that short-term attention context never leaks across episodes, while carrying forward the latest fast weights to preserve accumulated knowledge across consecutive episodes.

We deliberately do not further complicate the memory mechanism of the VLM, as a clean BC recipe already yields a strong baseline policy competitive with recent methods that use more complex designs. Building on this simple baseline allows us to examine TTT-E2E without confounding factors.

\noindent\textbf{Adding fast weights with gating.} Following~\cite{ttt_e2e}, we add fast-weight MLPs only in the last $1/4$ of the transformer blocks, incurring only modest parameter and latency overhead. Each fast-weight MLP shares the same architecture as the pre-trained VLM MLPs but is initialized from scratch, which we empirically find performs better. At test time and in the training inner loop, only these fast-weight MLPs are updated, with their initialization serving as $\theta_0$ in our general framework. To safely integrate the newly initialized fast-weight MLPs into the pre-trained VLM without disrupting its existing knowledge, we gate each fast-weight MLP output with $\tanh(\alpha)$ using a learnable scalar $\alpha \in \mathbb{R}$ initialized to $0.3$, similar to~\cite{flamingo,ttt_video_generation}. Concretely, each modified transformer block computes:
\begin{align}
    X &\gets X + \mathrm{Attn}(X), \\
    X &\gets X + \mathrm{MLP}(X), \\
    X &\gets X + \tanh(\alpha)\cdot\mathrm{FastMLP}(X).
\end{align}

\subsubsection{Efficient training}\label{sec:method_efficient_train}
Since we concatenate multiple expert trajectories into a long sequence and perform inner-loop gradient descent with a large VLM, efficient training on modern hardware like GPUs is critical. We address this through both algorithmic design and implementation optimizations.

On the algorithmic side, computing the exact gradient $\nabla_{\theta_0}\mathcal{L}(\theta_0)$---as in MAML~\cite{maml} and the original TTT-E2E for language modeling~\cite{ttt_e2e}---requires storing or rematerializing the intermediate weights $\theta$ after each inner-loop gradient step for outer-loop backpropagation. Because \textsc{TrajectorySGD} performs multiple gradient steps per trajectory, this incurs substantial compute and memory overhead. To overcome this challenge, we adopt a first-order approximation of $\nabla_{\theta_0}\mathcal{L}(\theta_0)$, similar to FOMAML~\cite{maml,reptile}, which approximates the Jacobian of the inner-loop adaptation with respect to the initialization as the identity.

Specifically, starting from
\begin{equation}
\begin{aligned}
    \nabla_{\theta_0}\mathcal{L}(\theta_0)
    &= \frac{1}{T}\sum_{t=1}^T
    \nabla_{\theta_0}\mathcal{L}_t(\theta_{t-1})\\
    &= \frac{1}{T}\sum_{t=1}^T
    \left[
    \prod_{i=1}^{t-1}
    \left(\frac{\partial\theta_i}{\partial\theta_{i-1}}\right)^\top
    \right]
    \nabla_{\theta_{t-1}}\mathcal{L}_t(\theta_{t-1}),
\end{aligned}
\end{equation}
and applying the approximation
\begin{equation}
    \frac{\partial\theta_{i}}{\partial\theta_{i-1}} \approx I,
\end{equation}
we obtain
\begin{equation}
    \nabla_{\theta_0}\mathcal{L}(\theta_0)\approx\frac{1}{T}\sum_{t=1}^T\nabla_{\theta_{t-1}}\mathcal{L}_t(\theta_{t-1}),
\end{equation}
which is simply the average of the first-order gradients from each task's trajectory with respect to its current weights $\theta_{t-1}$. In practice, this is implemented by applying \textsc{StopGrad} to each inner-loop gradient $\nabla_\theta\ell_k$, which is natively supported in modern deep learning frameworks such as PyTorch~\cite{pytorch} and JAX~\cite{jax}.

On the implementation side, because the fast-weight MLPs reside only in the last $1/4$ of the transformer blocks, the inner loop does not need to backpropagate through the entire VLM. Furthermore, when predicting actions for the current trajectory with $\pi(o^t_i;\theta_{t-1})$, we cache the input activations to the first fast-weight block and reuse them in \textsc{TrajectorySGD}, avoiding redundant forward passes through the vision encoder and the first $3/4$ of the transformer blocks. For TTT, we also set the mini-batch size to $b=8$ action steps (approximately $2{,}048$ tokens), enabling efficient parallelization on modern GPUs.

\subsubsection{Inference}\label{sec:method_inference}
Compared with a frozen navigation policy, the inference overhead of our method arises solely from performing TTT on a DAgger-corrected rollout trajectory. However, since inference latency is dominated by the rollout phase (analogous to the decoding in language models), whereas TTT operates on an already-collected trajectory and can be parallelized within each mini-batch (analogous to the prefill in language models), this overhead is modest. Moreover, TTT only requires the more expensive backward pass on mini-batches that contain DAgger action labels; because these labels are sparse, many mini-batches can be skipped (as in Algorithm~\ref{alg:trajectory-sgd}).

\section{Experiments}

\noindent\textbf{Evaluation benchmarks and metrics.}
We evaluate on the object-goal navigation task~\cite{objectnav}
using the validation scenes of MP3D~\cite{mp3d},
HM3D-v1~\cite{habitatchallenge2022}, and
HM3D-v2~\cite{hm3dsem}.
We report the standard metrics: Success Rate (SR) and
Success weighted by Path Length (SPL)~\cite{navigation_metrics}.

\noindent\textbf{Training data.} We combine the publicly released human demonstrations for object navigation from Habitat-Web~\cite{habitatweb} and PIRLNav~\cite{pirlnav}---comprising approximately 70K trajectories in MP3D and 77K trajectories in HM3D-v1 training scenes---to train a single policy evaluated across all three benchmarks. None of the training scenes overlap with the validation scenes. To keep the data pipeline simple and isolate the effect of TTT-E2E, we do not use heuristics or priors to further synthesize or augment the training data.

\noindent\textbf{Implementation details.} Following recent works~\cite{hydranav,compassnav,streamvln,internnav2025}, we use Qwen2.5-VL-3B~\cite{qwen25vl} as the base model for BC and, as in~\cite{navila}, condition it on the 8 most recent frame-action pairs along with the current frame to predict the current action. Similar to~\cite{hydranav}, we perform full fine-tuning for 3 epochs using a cosine learning-rate schedule with 10\% linear warmup, peaking at 3e-5 and decaying to 3e-6. We use the AdamW optimizer with $(\beta_1, \beta_2) = (0.9, 0.999)$, weight decay of $0$, and gradient clipping of $1$. We concatenate 4 human demonstrations from the same scene into a single sequence and use a global batch size of 64 sequences. For the TTT inner loop, we perform SGD with learning rate $\eta = 1$ and mini-batch size $b = 8$ action steps per trajectory~(approximately $2{,}048$ tokens) for parallelization. We also apply gradient clipping of $1$ to the fast-weight updates and add an RMSNorm~\cite{rmsnorm} after each fast-weight MLP, following~\cite{ttt_e2e}.

\subsection{Evaluation protocols}
\noindent\textbf{Evaluation tasks in a stream}\\
We concatenate all task episodes from the same scene into a single stream and roll them out sequentially. Throughout the experiments, we explicitly indicate when a policy receives DAgger corrections upon a failed rollout and performs online fine-tuning with the resulting action labels.

Specifically, MP3D, HM3D-v1, and HM3D-v2 contain 11, 20, and 36 validation scenes, respectively, with roughly 192, 96, and 22 episodes per scene. To avoid ordering artifacts and reduce variance, we sample 224 streams with random episode orders for MP3D and 448 each for HM3D-v1 and HM3D-v2~(scaled up for their larger scene counts), balanced across scenes and covering all episodes.

Importantly, all reported metrics are computed from the policy's original rollout on each task, prior to receiving any DAgger correction. To report global SR and SPL, we average over all task indices across all streams; to report per-task-index SR and SPL, we average over all streams at each individual task index.

\noindent\textbf{DAgger rules}\\
We simulate expert DAgger interventions in the Habitat simulator using the following rules:
\begin{itemize}
    \item The first intervention begins where a failed rollout ends, rejecting any \textsc{END} at an incorrect target so the episode can continue;
    \item Subsequent interventions trigger when the policy stalls for more than 40 action steps or emits \textsc{END} at an incorrect target, in which case the \textsc{END} is rejected and overridden by immediate expert takeover;
    \item Each intervention guides the policy toward the nearest valid target along the shortest path for at most 20 action steps before returning control to the policy, emitting \textsc{END} if a valid target is reached;
    \item If another 500 action steps elapse without success, the expert guides the policy to the nearest valid target along the shortest path and emits \textsc{END}.
\end{itemize}

\noindent Under these rules, there is no complex failure diagnosis, temporal rollback, state reset, or dense demonstration, and expert intervention is typically limited to brief, local corrections. This protocol is motivated by practical household deployment, where a user cannot continuously supervise the robot and only intervenes occasionally when a task fails.

\noindent\textbf{Method notations}
\begin{itemize}
    \item \textit{TTT-E2E frozen}: A TTT-E2E policy meta-learned at training time, with weights kept frozen at test time.
    \item \textit{TTT-E2E online}: The same TTT-E2E policy, with fast weights updated via online DAgger fine-tuning at test time.
    \item \textit{SWA frozen}: A sliding-window attention policy trained with the same recipe but without meta-learning, with weights kept frozen at test time.
    \item \textit{SWA online}: The same SWA policy, with weights updated via online DAgger fine-tuning at test time. Since SWA lacks the dedicated fast-weight MLPs, we fine-tune the original MLPs in the last $1/4$ blocks.
\end{itemize}

\noindent Thus, \textit{SWA frozen} and \textit{SWA online} serve as controlled baselines.

\begin{figure*}[t]
\centering
\begin{subfigure}[t]{0.45\textwidth}
    \centering
    \includegraphics[width=\linewidth]{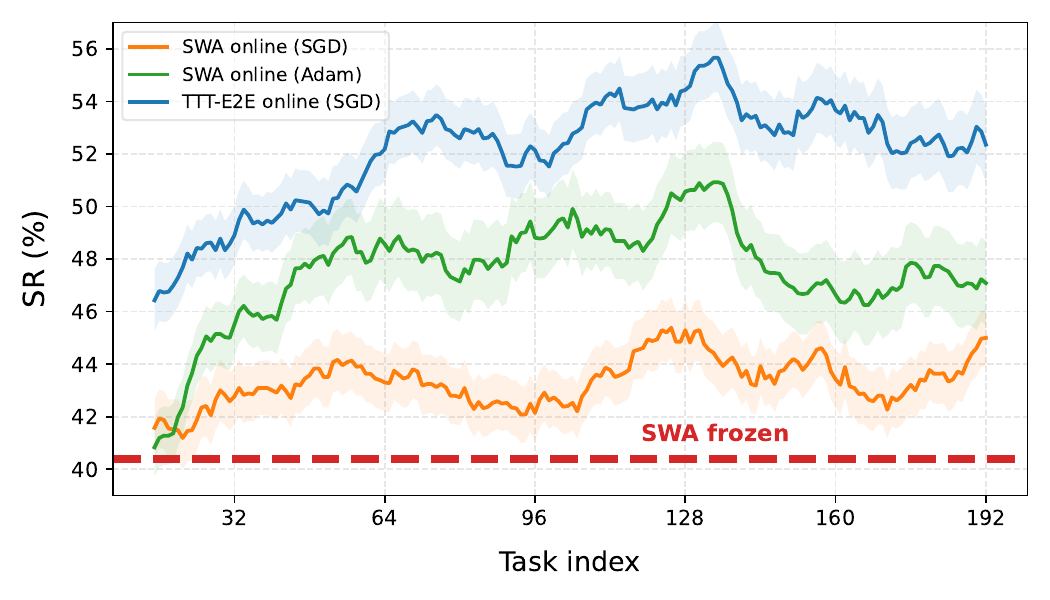}
    \caption{Per-task-index SR within a task stream. \textit{TTT-E2E online} with plain SGD ($\eta = 1$) achieves a stronger improvement and higher overall SR than \textit{SWA online} across optimizers with tuned learning rates. Solid lines and shaded regions denote the mean and $\pm 1$ standard error across 224 task streams after applying a 15-task moving average to each stream.}
    \label{fig:index-sr}
\end{subfigure}
\hfill
\begin{subfigure}[t]{0.45\textwidth}
    \centering
    \includegraphics[width=\linewidth]{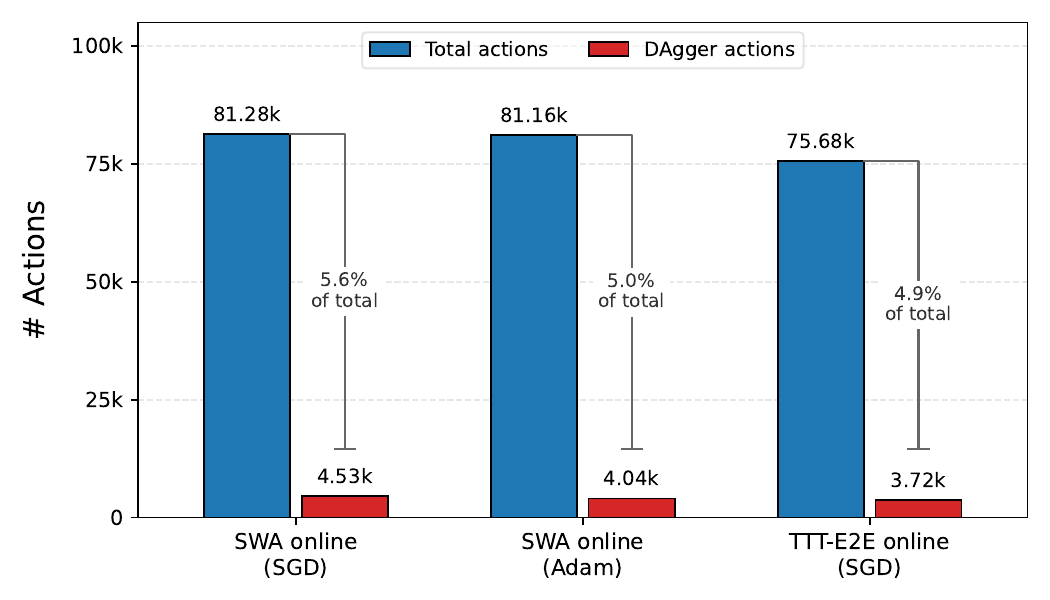}
    \caption{Average total actions and DAgger corrective actions in a task stream. DAgger corrective actions are very sparse and roughly account for only 5\% of total actions, and \textit{TTT-E2E online} receives fewer DAgger corrections than \textit{SWA online}.}
    \label{fig:dagger-actions}
\end{subfigure}
\caption{Comparison of within-stream performance and number of received DAgger corrections between \textit{TTT-E2E online} and standard online fine-tuning (\textit{SWA online}) on MP3D validation scenes. \textit{TTT-E2E online} achieves higher SR and better improvement with fewer corrections.}
\label{fig:sr-analysis}
\end{figure*}

\subsection{TTT-E2E vs. Standard Online Fine-Tuning}\label{sec:e2e-vs-non-e2d}
In this section, we verify the effectiveness of meta-learning by comparing how performance evolves over a task stream for \textit{TTT-E2E online} and \textit{SWA online}---representing end-to-end learned TTT and standard online fine-tuning, respectively.

Figure~\ref{fig:index-sr} shows the per-task-index SR of each method on MP3D. Because \textit{SWA online} does not meta-learn TTT with a preset optimization configuration, we perform a learning-rate sweep for each optimizer~(see Appendix~\ref{appendix:online-ft-config}) and report the best resulting curve.

\textit{TTT-E2E online} outperforms all \textit{SWA online} variants across optimizers and tuned learning rates, despite using plain SGD with learning rate $\eta = 1$, matching its training inner loop. In contrast, with the same SGD optimizer, \textit{SWA online} barely improves over \textit{SWA frozen}. With the Adam optimizer and a carefully tuned learning rate, \textit{SWA online} achieves larger gains, yet still falls short of \textit{TTT-E2E online} despite higher memory and compute overhead.

Figure~\ref{fig:dagger-actions} shows the average total actions taken in a task stream and the number of DAgger corrective actions received on MP3D. Under our DAgger rules, corrections are sparse: averaged across all streams, the per-stream ratio of DAgger corrective actions to total actions~(including all actions executed by either the policy or DAgger throughout stream evaluation) is small---for example, for \textit{TTT-E2E online}, it is only 4.9\% on MP3D, and similarly 5.0\% on HM3D-v1 and 3.9\% on HM3D-v2. Despite receiving fewer corrections, \textit{TTT-E2E online} notably outperforms \textit{SWA online}. These results confirm the effectiveness of TTT-E2E for improving online under sparse DAgger supervision at test time.

\subsection{TTT-E2E vs. More Training-Time Compute}
In this section, we investigate whether simply scaling training-time compute is more effective for generalization than TTT-E2E, by comparing against an SWA policy trained without meta-learning but given additional training-time compute. Within the scope of this work, we consider two standard ways of scaling training-time compute---(i)~behavior cloning for more epochs on fixed data, and (ii)~conventional DAgger fine-tuning in training scenes. In both scenarios, the SWA policy weights are kept frozen at test time for comparison with \textit{TTT-E2E online}.

\begin{figure*}[t]
\centering
\begin{subfigure}[t]{0.45\textwidth}
    \centering
    \includegraphics[width=\linewidth]{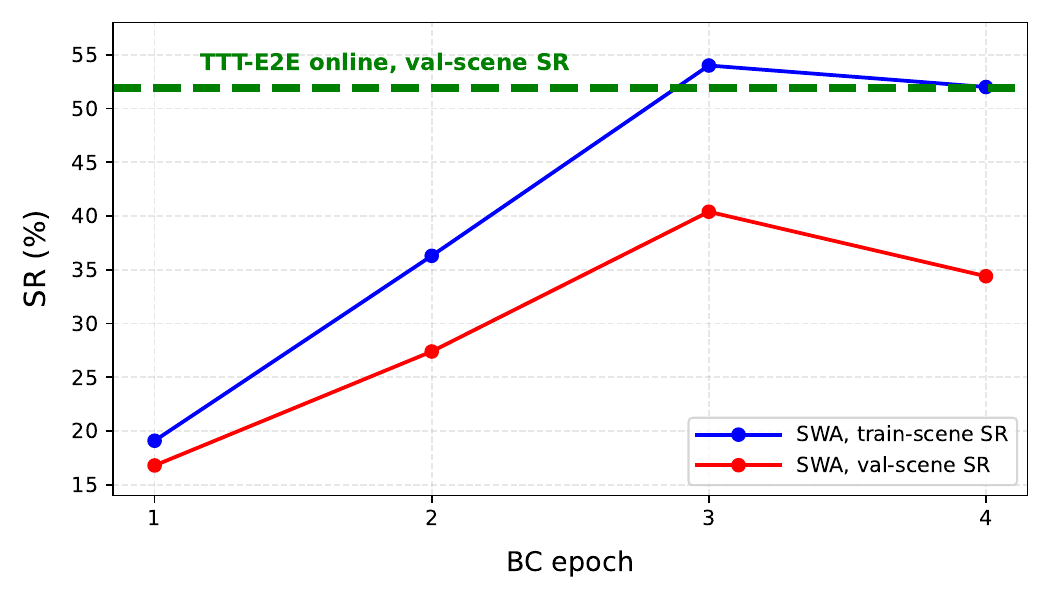}
    \caption{Effect of increasing BC training epochs on SR. SR on both held-out episodes in training scenes and validation scenes first increases and then decreases due to overfitting on expert demonstrations, remaining below \textit{TTT-E2E online} on validation scenes.}
    \label{fig:BC_epochs}
\end{subfigure}
\hfill
\begin{subfigure}[t]{0.45\textwidth}
    \centering
    \includegraphics[width=\linewidth]{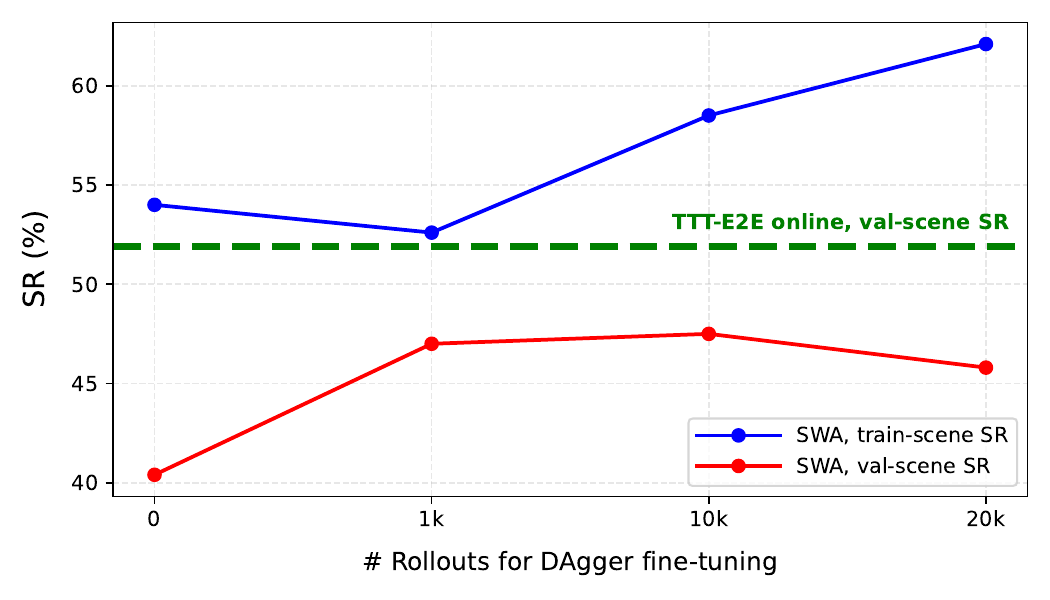}
    \caption{Effect of conventional DAgger fine-tuning in training scenes with an increasing rollout budget on SR. SR on held-out episodes in training scenes keeps improving, whereas validation-scene SR plateaus due to the distribution gap and remains below \textit{TTT-E2E online}.}
    \label{fig:dagger-ft}
\end{subfigure}
\vspace{-5pt}
\caption{Effect of two approaches to scaling training-time compute with weights frozen at test time, compared against \textit{TTT-E2E online}, which learns continually at test time.}
\vspace{-5pt}
\label{fig:sr-analysis}
\end{figure*}

\subsubsection{Behavior Cloning for More Epochs}
Given an existing large dataset of expert demonstrations that is expensive to expand further, the most straightforward approach is to train for more epochs so the policy imitates the expert more closely and potentially generalizes better.

To evaluate this approach, we track the performance of an SWA policy on MP3D across 4 BC epochs. We evaluate checkpoints on both held-out episodes~(not covered by human demonstrations) in seen training scenes and episodes in unseen validation scenes, plotting the results in Fig.~\ref{fig:BC_epochs}.

As expected, SR on both training and validation scenes improves from the $1\text{st}$ to $3\text{rd}$ epoch, after which it decreases, likely due to overfitting to the limited expert demonstrations. Interestingly, SR drops not only on unseen validation scenes, but also on held-out episodes in training scenes, indicating that overfitting occurs not only at the scene level but also at the behavior level. Consequently, naively increasing BC epochs does not enable \textit{SWA frozen} to outperform \textit{TTT-E2E online}---as shown in Fig.~\ref{fig:BC_epochs}, the red curve peaks and remains below the green dashed line.

\subsubsection{DAgger Fine-Tuning in Training Scenes}
To broaden coverage of desirable behaviors across diverse states, it is common to perform DAgger fine-tuning after BC by collecting on-policy rollouts in training scenes, obtaining expert DAgger corrections, and fine-tuning the policy on the resulting dataset. Although far smaller than the initial BC dataset, this process still typically requires a substantial number of rollouts and correction labels.

To study this approach, we collect on-policy rollouts from the best SWA checkpoint~(3 BC epochs) under three budgets---1K, 10K, and 20K rollouts in MP3D training scenes---using the same DAgger rules defined in Section~3.1. Following prior work~\cite{hydranav,correctnav,robottt,recova}, we fine-tune on the entire collected dataset, supervising on actions from originally successful trajectories and DAgger corrections. Because the resulting dataset is smaller, we reduce the global batch size to $1/4$ of that used in BC to ensure sufficient training steps, and train for 1 epoch per budget, as additional epochs yielded no noticeable gains.

Fig.~\ref{fig:dagger-ft} shows the results. As expected, DAgger fine-tuning effectively corrects failure behaviors, yielding a substantial boost in SR. As the rollout budget grows, SR on held-out episodes in training scenes rises steadily, unlike the degradation seen with additional BC epochs. However, SR on unseen validation scenes increases initially and then plateaus, remaining well below \textit{TTT-E2E online}. We hypothesize that training-time DAgger fine-tuning primarily identifies and corrects failure modes specific to the training scenes, which may not cover failure modes encountered in unseen validation scenes.

One limitation of this study is that we apply the same DAgger rules at training time and test time. While useful as a controlled comparison, more sophisticated rules could be designed for training time---for example, a robot manufacturer could supply denser or more complex corrections. We leave exploring richer training-time DAgger rules to future work.

\begin{table*}[t]
\centering
\setlength{\aboverulesep}{0pt}
\setlength{\belowrulesep}{0pt}
\setlength{\tabcolsep}{4pt}
\caption{Overall object navigation benchmark results. Bold and underline mark the best and second-best scores within each group and metric column.}
\label{tab:bench-results}

\resizebox{0.94\textwidth}{!}{%
\begin{tabular}{@{}lllcc*{6}{w{c}{4.5em}}@{}}
\toprule
{} & {} & {} &
\multicolumn{2}{c}{Observations} &
\multicolumn{2}{c}{MP3D} &
\multicolumn{2}{c}{HM3D-v1} &
\multicolumn{2}{c@{}}{HM3D-v2} \\
\cmidrule(lr){4-5}
\cmidrule(lr){6-7}
\cmidrule(lr){8-9}
\cmidrule(lr){10-11}
Method & Venue & Policy model & Depth & Odometry
& SR (\%) $\uparrow$ & SPL (\%) $\uparrow$
& SR (\%) $\uparrow$ & SPL (\%) $\uparrow$
& SR (\%) $\uparrow$ & SPL (\%) $\uparrow$ \\
\midrule
\multicolumn{11}{@{}l}{\textit{Training-free}} \\
\addlinespace[2pt]
ESC~\cite{esc} & ICML '23 & -- & \ding{51} & \ding{51}
& 28.7 & 14.2 & 39.2 & 22.3 & -- & -- \\
VLFM~\cite{vlfm} & ICRA '24 & VER PointNav & \ding{51} & \ding{51}
& 36.4 & 17.5 & 52.5 & 30.4 & 63.5 & 32.5 \\
OpenFMNav~\cite{openfmnav} & NAACL '24 & GPT-4 & \ding{51} & \ding{51}
& 37.2 & 15.7 & 54.9 & 24.4 & -- & -- \\
TriHelper~\cite{trihelper} & IROS '24 & RoBERTa & \ding{51} & \ding{51}
& -- & -- & 56.5 & 25.3 & -- & -- \\
SG-Nav-GPT~\cite{sgnav} & NeurIPS '24 & GPT-4 & \ding{51} & \ding{51}
& 40.2 & 16.0 & 54.0 & 24.9 & 49.6 & 25.5 \\
UniGoal~\cite{unigoal} & CVPR '25 & LLaMA-2-7B & \ding{51} & \ding{51}
& 41.0 & 16.4 & 54.5 & 25.1 & -- & -- \\
ApexNav~\cite{apexnav} & RA-L '25 & -- & \ding{51} & \ding{51}
& 39.2 & 17.8 & 59.6 & 33.0
& 76.2 & 38.0 \\
WMNav~\cite{wmnav} & IROS '25 & Gemini 1.5 Pro & \ding{51} & \ding{51}
& 45.4 & 17.2 & 58.1 & 31.2 & 72.2 & 33.3 \\
PIGEON-ZeroShot~\cite{pigeon} & CoRL '26 & GPT-4o & \ding{51} & \ding{51}
& \textbf{52.6} & \underline{18.5} & \textbf{67.1} & \textbf{35.8} & \underline{79.6} & \underline{38.1} \\
BeliefMapNav~\cite{beliefmapnav} & NeurIPS '25 & VER PointNav & \ding{51} & \ding{51}
& 37.3 & 17.6 & 61.4 & 30.6 & -- & -- \\
SysNav~\cite{sysnav} & arXiv '26 & Gemini 2.5 Flash & \ding{51} & \ding{51}
& 50.7 & 18.1
& \underline{63.7} & 30.5 & \textbf{80.8} & 37.2 \\
STRIVE~\cite{strive} & ICRA '26 & Gemini 2.0 Flash & \ding{51} & \ding{51}
& \underline{52.3} & \textbf{23.1}
& 62.9 & \underline{34.2}
& \underline{79.6} & \textbf{38.7} \\
\midrule
\multicolumn{11}{@{}l}{\textit{Learning-based, RGB-D + odometry}} \\
\addlinespace[2pt]
SemExp~\cite{semexp} & NeurIPS '20 & Semantic policy network & \ding{51} & \ding{51}
& 36.0 & 14.4 & -- & -- & -- & -- \\
PONI~\cite{poni} & CVPR '22 & U-Net & \ding{51} & \ding{51}
& 31.8 & 12.1 & -- & -- & -- & -- \\
CompassNav~\cite{compassnav} & ICLR '26 & Qwen2.5-VL-7B & \ding{51} & \ding{51}
& \underline{42.0} & \underline{17.5}
& \underline{56.6} & \underline{27.6}
& \underline{61.6} & \underline{27.8} \\
IntentNav~\cite{intentnav} & CoRL '26 & InternVL3-2B & \ding{51} & \ding{51}
& \textbf{53.8} & \textbf{23.1}
& \textbf{70.5} & \textbf{34.6}
& \textbf{82.2} & \textbf{38.5} \\
\midrule
\multicolumn{11}{@{}l}{\textit{Learning-based, RGB-only}} \\
\addlinespace[2pt]
ZSON~\cite{zson} & NeurIPS '22 & ResNet-50 / RNN & \ding{55} & \ding{55}
& 15.3 & 4.8 & 25.5 & 12.6 & -- & -- \\
PixNav~\cite{pixnav} & ICRA '24 & GPT-4 & \ding{55} & \ding{55}
& -- & -- & 37.9 & 20.5 & -- & -- \\
NaVid~\cite{navid} & RSS '24 & Vicuna-7B & \ding{55} & \ding{55}
& -- & -- & 32.5 & 21.6 & -- & -- \\
Uni-NaVid~\cite{uninavid} & RSS '25 & Vicuna-7B & \ding{55} & \ding{55}
& -- & -- & -- & -- & \textbf{73.7} & \textbf{37.1} \\
Hydra-Nav-SFT~\cite{hydranav} & ICML '26 & Qwen2.5-VL-7B & \ding{55} & \ding{55}
& \underline{49.0} & 16.5 & -- & --
& \underline{72.9} & 27.7 \\
\addlinespace[2pt]
\hdashline
\addlinespace[2pt]
\textbf{\textit{SWA frozen}} & -- & Qwen2.5-VL-3B & \ding{55} & \ding{55}
& 40.3 & 16.5 & \underline{66.2} & 35.5 & 69.0 & 32.2 \\
\textbf{\textit{TTT-E2E frozen}~(ours)} & -- & Qwen2.5-VL-3B
& \ding{55} & \ding{55}
& 43.5 & 17.2
& 65.5 & \underline{36.2} & 68.6 & 32.0 \\
\addlinespace[2pt]
\hdashline
\addlinespace[2pt]
\multicolumn{11}{@{}l}{\textit{w/ online DAgger FT at test time~(all use SGD)}} \\
\addlinespace[2pt]
\textbf{\textit{SWA online}} & -- & Qwen2.5-VL-3B & \ding{55} & \ding{55}
& 43.4 & \underline{17.5} & \underline{66.2} & 35.6 & 68.6 & 32.0 \\
\textbf{\textit{TTT-E2E online}~(ours)} & -- & Qwen2.5-VL-3B
& \ding{55} & \ding{55}
& \textbf{51.9} & \textbf{19.8}
& \textbf{70.1} & \textbf{38.8}
& 71.0 & \underline{33.3} \\
\bottomrule
\end{tabular}%
}

\par\smallskip
\begin{minipage}{\textwidth}
\footnotesize
Baseline results are taken from their respective papers or compiled following IntentNav~\cite{intentnav} and Hydra-Nav~\cite{hydranav}.
\end{minipage}
\vspace{-10pt}

\end{table*}

\subsection{Overall Comparison with Prior Works}\label{sec:overall-compare}
Table~\ref{tab:bench-results} provides an overall comparison with recent prior works on object navigation. Rather than claiming strict superiority---as prior methods do not assume test-time DAgger corrections, making our setting orthogonal---our goal is twofold: (i)~to confirm the validity of TTT-E2E even without test-time DAgger corrections, and (ii)~to examine whether, when sparse test-time corrections are available, continual learning with a smaller model can compete with frozen policies that rely on a larger model, more training data, or additional sensors.

First, both \textit{SWA frozen} and \textit{TTT-E2E frozen} outperform the recent CompassNav, a strong learning-based method, on HM3D-v1 and HM3D-v2~(with \textit{TTT-E2E frozen} also surpassing it in SR on MP3D), confirming the soundness of our simple training recipe. \textit{TTT-E2E frozen} also outperforms \textit{SWA frozen} on the more challenging MP3D benchmark. We hypothesize that expert demonstrations within the same scene share common structural patterns, which are captured by the fast weights during meta-training and facilitate smoother learning.

Second, when sparse DAgger corrections are provided at test time, \textit{TTT-E2E online} improves substantially over \textit{TTT-E2E frozen}, whereas \textit{SWA online} shows minimal gain. Notably, by learning at test time, \textit{TTT-E2E online} achieves competitive performance against both Hydra-Nav-SFT on MP3D and HM3D-v2 despite using a smaller backbone and less training data and IntentNav on MP3D and HM3D-v1 despite using RGB-only observations without extra sensors or hand-crafted navigation heuristics---providing a proof of concept for the value of TTT in embodied navigation.

\subsection{Backward and Forward Transfer Analysis}
As with any continual learning method, we evaluate \textit{TTT-E2E online} along two foundational dimensions~\cite{gem}: backward transfer---whether the policy retains knowledge from past episodes without catastrophic forgetting~\cite{catastrophic_forgetting}---and forward transfer---whether it sustains its learned gains on unseen future episodes within the same scene or in a new scene once DAgger corrections stop. These properties are essential for real-world deployment, where a policy after TTT must perform reliably on previously encountered tasks, new tasks without further supervision, and even when the environment has changed.

\begin{table}[h]
\centering
\setlength{\tabcolsep}{4pt}
\caption{Backward and forward transfer of \textit{TTT-E2E online} after online DAgger fine-tuning on the first 64 tasks in a stream.}
\label{tab:forget-gen}
\begin{tabular}{@{}lccccc@{}}
\toprule
& & & \multicolumn{3}{c}{SR~(\%)} \\
\cmidrule(l){4-6}
Transfer type & Task IDs & Scene & Before TTT & After TTT & Gain \\
\midrule
Backward  & 1--64   & Same  & 43.67 & 52.54 & +8.87 \\
Forward (same scene)  & 65--192 & Same  & 43.43 & 51.62 & +8.19 \\
Forward (cross scene) & 65--192 & Different & 43.43 & 48.01 & +4.58 \\
\bottomrule
\end{tabular}
\end{table}

To evaluate these properties, we divide task streams in MP3D into two segments---tasks 1--64 and tasks 65--192. We perform online DAgger fine-tuning for \textit{TTT-E2E online} only on the first segment, then freeze its weights and evaluate: (i)~backward transfer~(knowledge retention) by re-evaluating on tasks from the first segment; (ii)~within-scene forward transfer by evaluating on unseen tasks from the second segment in the same scene; and (iii)~cross-scene forward transfer by evaluating on second-segment tasks in a stream sampled from a randomly selected different scene. We sample 224 such task streams across the 11 MP3D validation scenes and report SR averaged over each segment across all streams.

As shown in Table~\ref{tab:forget-gen}, the policy exhibits strong positive backward transfer, maintaining an SR gain of 8.87\% without catastrophic forgetting~\cite{catastrophic_forgetting}. It also achieves strong within-scene forward transfer to unseen tasks in the same scene, yielding an SR gain of 8.19\%. Finally, when evaluated on tasks from a different scene, TTT still demonstrates positive cross-scene forward transfer with a gain of 4.58\%, smaller than the within-scene gains. We argue that this is not a bug but a feature of TTT, which generalizes most effectively to the exact target scene by specializing to it, while still enabling positive transfer to other scenes.

\subsection{Computational Efficiency}
In Sections~\ref{sec:method_efficient_train} and~\ref{sec:method_inference}, we described the architectural and systems designs that enable efficient training and inference for TTT-E2E. Here, we benchmark training throughput and inference latency on modern GPU hardware to confirm that TTT-E2E maintains reasonable efficiency in practice.

\begin{figure}[h]
\centering
\begin{subfigure}[t]{0.42\linewidth}
    \centering
    \includegraphics[width=\linewidth]{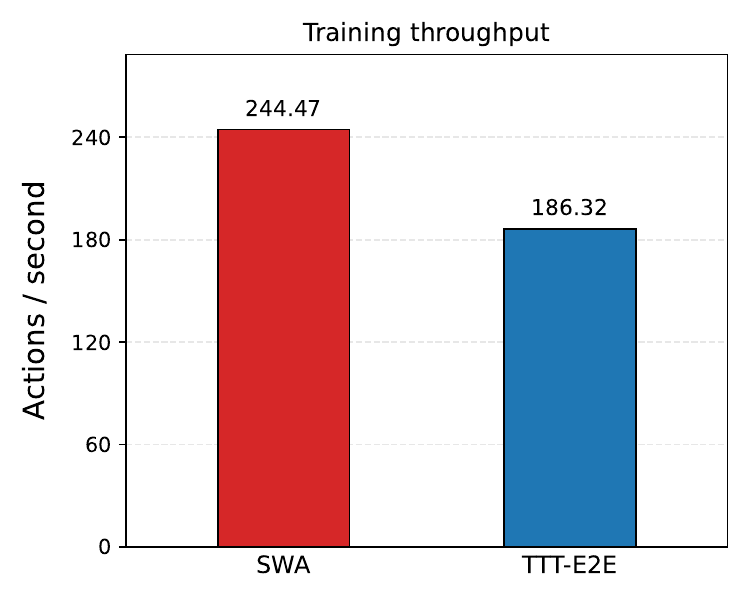}
    \caption{The training throughput of TTT-E2E is about 76\% of SWA's due to fast-weight updates. This overhead is controlled by restricting fast weights to the final $1/4$ of transformer blocks, while caching inputs to the first fast-weight block avoids redundant recomputation.}\label{fig:efficiency-train}
\end{subfigure}
\hfill
\begin{subfigure}[t]{0.42\linewidth}
    \centering
    \includegraphics[width=\linewidth]{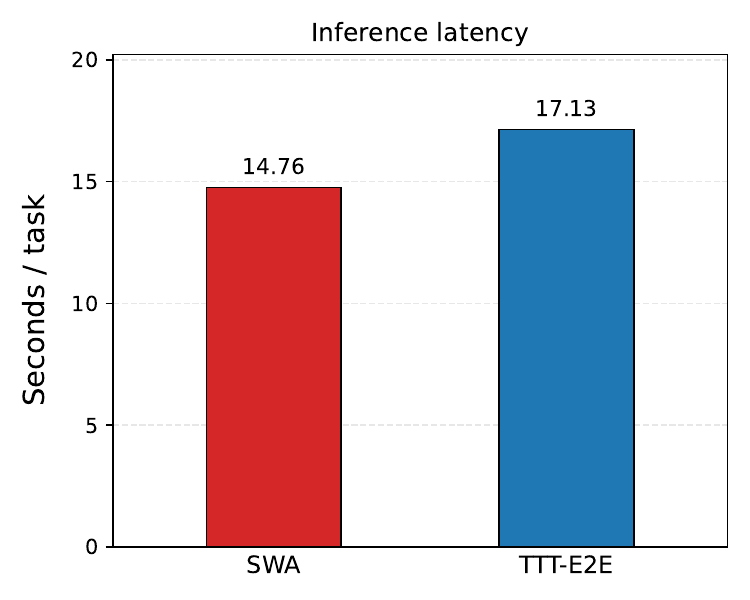}
    \caption{The inference latency of TTT-E2E is about 16\% higher than that of SWA due to fast-weight updates. Because autoregressive rollout inference is predominantly memory-bound, the relative overhead of updating fast weights is smaller than during training.}\label{fig:efficiency-inference}
\end{subfigure}
\caption{Training and inference efficiency of TTT-E2E compared with SWA. Results are averaged over 10 trials~(standard deviation $<1\%$ of the mean in all settings). TTT-E2E incurs modest training overhead and even smaller inference overhead.}
\vspace{-5pt}
\end{figure}

We benchmark training throughput on a single node with 8 H100 GPUs for our 3B-backbone model, using a global batch size of 8 sequences, each consisting of 4 trajectories of 128 action steps~(roughly the average length of expert demonstrations in our BC dataset). From a computational perspective, the primary difference between SWA and TTT-E2E during training is that TTT-E2E performs an additional \textsc{TrajectorySGD} update after each trajectory in a sequence except the last. For sliding-window attention outside \textsc{TrajectorySGD}, we use PyTorch's \textsc{FlexAttention} API to tune a block size that maximizes parallelism under memory constraints, whereas inside \textsc{TrajectorySGD} the block size is restricted to the TTT mini-batch size $b$ due to the sequential nature of mini-batch SGD. As shown in Figure~\ref{fig:efficiency-train}, with a reasonably large mini-batch size of $b=8$ action steps, TTT-E2E retains about $76\%$ of SWA's training throughput~(244.47 vs.\ 186.32~actions/s).

We benchmark inference latency on 1 H100 GPU for our 3B-backbone model using a batch size of 1 rollout of 128 action steps. Computationally, the difference between SWA and TTT-E2E at test time is an additional \textsc{TrajectorySGD} call following a rollout. As shown in Figure~\ref{fig:efficiency-inference}, because inference is dominated by the rollout phase---which decodes one action per step and is memory-bound---the parallelized \textsc{TrajectorySGD} update~(with TTT mini-batch size $b=8$) adds only about $16\%$ latency overhead~(14.76 vs.\ 17.13~s/task).

Further efficiency improvements are possible by increasing $b$, reducing the number of fast-weight MLPs, or applying custom kernel optimizations, which we leave to future work.

\section{Related Work}

\noindent\textbf{Object Navigation} requires an agent to find a target object in an unseen environment under partial observability. Earlier work used reinforcement learning or modular mapping~\cite{semexp,poni,zson}. More recent methods use pre-trained vision-language models either to guide exploration and waypoint selection without task-specific training~\cite{esc,vlfm,sgnav,openfmnav,unigoal,wmnav,strive} or fine-tune them to predict actions or subgoals from expert demonstrations~\cite{navid,uninavid,hydranav,compassnav,intentnav}. Agentic approaches accumulate scene knowledge with frozen policy weights by maintaining evolving navigation memories~\cite{evolvenav} or persistent notes and executable skills~\cite{asena}. In contrast, we formulate object navigation as a continual learning problem on a sequential task stream with sparse DAgger corrections at test time, updating the policy's fast weights online as new episodes arrive.

\noindent\textbf{Test-Time Training} (TTT) lets each test instance define its own learning problem~\cite{ttt_rot}. One common form is TTT on nearest neighbors, which increases effective model capacity by fitting local models on retrieved neighbors in classical regression and classification~\cite{stone1977,local_learning,svm_knn} and language modeling~\cite{ttt_nn}. Another form is TTT for novel instances, which addresses distribution shift~\cite{ttt_rot,ttt_mae} or complex reasoning~\cite{ttt_mit,ttc_rl,ttt_discover} via self-supervision or synthesized data. TTT has also been used for long sequence memory by updating weights sequentially, starting with online self-supervision for manipulation~\cite{ttt_robot} and video segmentation~\cite{ttt_video}. For long-context language modeling, later works meta-learn TTT with KV-binding~(TTT-KVB)~\cite{ttt,ttt_done_right,titans,mesanet,nested_learning} or next-token prediction~\cite{nested_learning,ttt_e2e}. In embodied AI, recent works~\cite{robottt,ttt_wam} apply TTT-KVB to extend manipulation context windows. In this work, we formulate object navigation in a single environment as a sequence and extend TTT-E2E~\cite{ttt_e2e} so the policy improves continually from sparse DAgger corrections.

\noindent\textbf{Continual Learning} studies how an agent learns sequentially from a stream of tasks and transfers knowledge to future tasks~\cite{er,gem,mer}. Standard benchmarks typically present sequences of distinct tasks and emphasize preventing catastrophic forgetting~\cite{catastrophic_forgetting}. Common approaches regularize model parameters or outputs~\cite{ewc,si,mas,lwf}, or use episodic memory to constrain gradient updates~\cite{gem,agem} or replay past experience~\cite{er,der,mer}. In our work, tasks in each stream are correlated episodes in the same test environment. Alongside backward transfer, we emphasize how experience from earlier episodes improves performance on unseen future episodes.

\noindent\textbf{Learning to learn}, also known as meta-learning or bi-level optimization, has long been proposed as a key component of intelligence~\cite{schmidhuber1987,bengio1990,thrun1998,lake2017}. Gradient-based meta-learning differentiates through inner-loop optimization to learn hyperparameters~\cite{maclaurin2015}, update rules~\cite{andrychowicz2016}, or a parameter initialization as in MAML~\cite{maml}. To avoid the overhead of backpropagating through multi-step inner loops, prior works use implicit differentiation~\cite{imaml} or first-order approximations that bypass second-order derivatives~\cite{maml,reptile}. Following TTT-E2E~\cite{ttt_e2e}, we use a MAML-style outer loop to learn an initialization for inner-loop test-time updates during object navigation in unseen deployment environments, but replace second-order differentiation with our first-order variant.

\section{Limitations and Future Work}
We show that TTT-E2E enables an object navigation policy to learn continually at test time from sparse DAgger corrections and generalize to unseen future tasks. Across standard object navigation benchmarks, this approach outperforms tuned standard online fine-tuning, provides an effective alternative to scaling training-time compute, and rivals frozen policies built on larger backbones, more training data, or richer sensor inputs.

However, our evaluation relies on simulated expert interventions---generated by a shortest-path oracle in Habitat---as a proxy for human expert feedback. A key next step is to reduce or eliminate human involvement by leveraging frontier general-purpose agents or motion planners to supply automated corrective supervision at test time. Moreover, because our DAgger rules intervene only upon failure~(stagnation or premature termination), TTT-E2E improves success rate without substantially improving path efficiency; designing feedback mechanisms that also optimize environment-specific navigation efficiency remains an open direction. Finally, extending TTT-E2E to physical robot deployment and robotic manipulation will test its ability to learn at test time across continuous, higher-dimensional state and action spaces.

\bibliographystyle{unsrt}
\bibliography{references}

@inproceedings{esc,
  title     = {{ESC}: Exploration with Soft Commonsense Constraints for Zero-Shot Object Navigation},
  author    = {Zhou, Kaiwen and Zheng, Kaizhi and Pryor, Connor and Shen, Yilin and Jin, Hongxia and Getoor, Lise and Wang, Xin Eric},
  booktitle = {International Conference on Machine Learning},
  pages     = {42829--42842},
  year      = {2023},
  url       = {https://proceedings.mlr.press/v202/zhou23r.html}
}

@inproceedings{vlfm,
  title     = {{VLFM}: Vision-Language Frontier Maps for Zero-Shot Semantic Navigation},
  author    = {Yokoyama, Naoki and Ha, Sehoon and Batra, Dhruv and Wang, Jiuguang and Bucher, Bernadette},
  booktitle = {IEEE International Conference on Robotics and Automation},
  pages     = {42--48},
  year      = {2024},
  url       = {https://arxiv.org/abs/2312.03275}
}

@inproceedings{openfmnav,
  title     = {{OpenFMNav}: Towards Open-Set Zero-Shot Object Navigation via Vision-Language Foundation Models},
  author    = {Kuang, Yuxuan and Lin, Hai and Jiang, Meng},
  booktitle = {Findings of the Association for Computational Linguistics: NAACL 2024},
  pages     = {338--351},
  year      = {2024},
  doi       = {10.18653/v1/2024.findings-naacl.24},
  url       = {https://aclanthology.org/2024.findings-naacl.24/}
}

@inproceedings{trihelper,
  title     = {{TriHelper}: Zero-Shot Object Navigation with Dynamic Assistance},
  author    = {Zhang, Lingfeng and Zhang, Qiang and Wang, Hao and Xiao, Erjia and Jiang, Zixuan and Chen, Honglei and Xu, Renjing},
  booktitle = {IEEE/RSJ International Conference on Intelligent Robots and Systems},
  pages     = {10035--10042},
  year      = {2024},
  url       = {https://arxiv.org/abs/2403.15223}
}

@inproceedings{sgnav,
  title     = {{SG-Nav}: Online {3D} Scene Graph Prompting for {LLM}-Based Zero-Shot Object Navigation},
  author    = {Yin, H. and Xu, X. and Wu, Z. and Zhou, J. and Lu, J.},
  booktitle = {Advances in Neural Information Processing Systems},
  volume    = {37},
  pages     = {5285--5307},
  year      = {2024},
  url       = {https://arxiv.org/abs/2410.08189}
}

@inproceedings{unigoal,
  title     = {{UniGoal}: Towards Universal Zero-Shot Goal-Oriented Navigation},
  author    = {Yin, H. and Xu, X. and Zhao, L. and Wang, Z. and Zhou, J. and Lu, J.},
  booktitle = {Proceedings of the IEEE/CVF Conference on Computer Vision and Pattern Recognition},
  pages     = {19057--19066},
  year      = {2025},
  url       = {https://openaccess.thecvf.com/content/CVPR2025/html/Yin_UniGoal_Towards_Universal_Zero-shot_Goal-oriented_Navigation_CVPR_2025_paper.html}
}

@article{apexnav,
  title   = {{ApexNav}: An Adaptive Exploration Strategy for Zero-Shot Object Navigation with Target-Centric Semantic Fusion},
  author  = {Zhang, M. and Du, Y. and Wu, C. and Zhou, J. and Qi, Z. and Ma, J. and Zhou, B.},
  journal = {IEEE Robotics and Automation Letters},
  year    = {2025},
  url     = {https://arxiv.org/abs/2504.14478}
}

@inproceedings{wmnav,
  title     = {{WMNav}: Integrating Vision-Language Models into World Models for Object Goal Navigation},
  author    = {Nie, Dujun and Guo, Xianda and Duan, Yiqun and Zhang, Ruijun and Chen, Long},
  booktitle = {IEEE/RSJ International Conference on Intelligent Robots and Systems},
  year      = {2025},
  url       = {https://arxiv.org/abs/2503.02247}
}

@article{pigeon,
  title   = {{PIGEON}: {VLM}-Driven Object Navigation via Points of Interest Selection},
  author  = {Peng, Cheng and Zhang, Zhenzhe and Chi, Cheng and Wei, Xiaobao and Zhang, Yanhao and Wang, Heng and Wang, Pengwei and Wang, Zhongyuan and Liu, Jing and Zhang, Shanghang},
  journal = {arXiv preprint arXiv:2511.13207},
  year    = {2025},
  url     = {https://arxiv.org/abs/2511.13207}
}

@inproceedings{beliefmapnav,
  title     = {{BeliefMapNav}: {3D} Voxel-Based Belief Map for Zero-Shot Object Navigation},
  author    = {Zhou, Zibo and Hu, Yue and Zhang, Lingkai and Li, Zonglin and Chen, Siheng},
  booktitle = {Advances in Neural Information Processing Systems},
  year      = {2025},
  url       = {https://arxiv.org/abs/2506.06487}
}

@article{sysnav,
  title   = {{SysNav}: Multi-Level Systematic Cooperation Enables Real-World, Cross-Embodiment Object Navigation},
  author  = {Zhu, Haokun and Li, Zongtai and Liu, Zihan and Guo, Kevin and Lin, Zhengzhi and Cai, Yuxin and Chen, Guofei and Lv, Chen and Wang, Wenshan and Oh, Jean and Zhang, Ji},
  journal = {arXiv preprint arXiv:2603.06914},
  year    = {2026},
  url     = {https://arxiv.org/abs/2603.06914}
}

@inproceedings{strive,
  title     = {{STRIVE}: Structured Representation Integrating {VLM} Reasoning for Efficient Object Navigation},
  author    = {Zhu, Haokun and Li, Zongtai and Liu, Zhixuan and Wang, Wenshan and Zhang, Ji and Francis, Jonathan and Oh, Jean},
  booktitle = {IEEE International Conference on Robotics and Automation},
  year      = {2026},
  url       = {https://arxiv.org/abs/2505.06729}
}

@inproceedings{semexp,
  title     = {Object Goal Navigation Using Goal-Oriented Semantic Exploration},
  author    = {Chaplot, Devendra Singh and Gandhi, Dhiraj and Gupta, Abhinav and Salakhutdinov, Ruslan},
  booktitle = {Advances in Neural Information Processing Systems},
  volume    = {33},
  pages     = {4247--4258},
  year      = {2020},
  url       = {https://arxiv.org/abs/2007.00643}
}

@inproceedings{poni,
  title     = {{PONI}: Potential Functions for {ObjectGoal} Navigation with Interaction-Free Learning},
  author    = {Ramakrishnan, Santhosh Kumar and Chaplot, Devendra Singh and Al-Halah, Ziad and Malik, Jitendra and Grauman, Kristen},
  booktitle = {Proceedings of the IEEE/CVF Conference on Computer Vision and Pattern Recognition},
  pages     = {18890--18900},
  year      = {2022},
  url       = {https://arxiv.org/abs/2201.10029}
}

@inproceedings{compassnav,
  title     = {{CompassNav}: Steering from Path Imitation to Decision Understanding in Navigation},
  author    = {Li, LinFeng and Zhao, Jian and Xie, Yuan and Tan, Xin and Li, Xuelong},
  booktitle = {International Conference on Learning Representations},
  year      = {2026},
  url       = {https://arxiv.org/abs/2510.10154}
}

@inproceedings{intentnav,
  title     = {{IntentNav}: Learning Spatial-Visual Object Navigation from Human Demonstrations},
  author    = {Cai, Yuxin and Li, Zongtai and Wang, Maonan and Bao, Muyi and Zhu, Haokun and Bai, Ruofei and Zhao, Ding and Li, Zirui and Wang, Wenshan and Yau, Wei-Yun and Zhang, Ji and Lv, Chen},
  booktitle = {Conference on Robot Learning},
  year      = {2026},
  url       = {https://arxiv.org/abs/2606.08029}
}

@inproceedings{zson,
  title     = {{ZSON}: Zero-Shot Object-Goal Navigation Using Multimodal Goal Embeddings},
  author    = {Majumdar, Arjun and Aggarwal, Gunjan and Devnani, Bhavika and Hoffman, Judy and Batra, Dhruv},
  booktitle = {Advances in Neural Information Processing Systems},
  volume    = {35},
  pages     = {32340--32352},
  year      = {2022}
}

@inproceedings{pixnav,
  title     = {Bridging Zero-Shot Object Navigation and Foundation Models through Pixel-Guided Navigation Skill},
  author    = {Cai, W. and Huang, S. and Cheng, G. and Long, Y. and Gao, P. and Sun, C. and Dong, H.},
  booktitle = {IEEE International Conference on Robotics and Automation},
  pages     = {5228--5234},
  year      = {2024},
  url       = {https://arxiv.org/abs/2309.10309}
}

@inproceedings{navid,
  title     = {{NaVid}: Video-Based {VLM} Plans the Next Step for Vision-and-Language Navigation},
  author    = {Zhang, Jiazhao and Wang, Kunyu and Xu, Rongtao and Zhou, Gengze and Hong, Yicong and Fang, Xiaomeng and Wu, Qi and Zhang, Zhizheng and Wang, He},
  booktitle = {Robotics: Science and Systems},
  year      = {2024},
  url       = {https://arxiv.org/abs/2402.15852}
}

@inproceedings{uninavid,
  title     = {{Uni-NaVid}: A Video-Based Vision-Language-Action Model for Unifying Embodied Navigation Tasks},
  author    = {Zhang, Jiazhao and Wang, Kunyu and Wang, Shaoan and Li, Minghan and Liu, Haoran and Wei, Songlin and Wang, Zhongyuan and Zhang, Zhizheng and Wang, He},
  booktitle = {Robotics: Science and Systems},
  year      = {2025},
  url       = {https://arxiv.org/abs/2412.06224}
}

@inproceedings{hydranav,
  title     = {{Hydra-Nav}: Object Navigation via Adaptive Dual-Process Reasoning},
  author    = {Wang, Zixuan and Fang, Huang and Wang, Shaoan and Luo, Yuanfei and Dong, Heng and Li, Wei and Gan, Yiming},
  booktitle = {International Conference on Machine Learning},
  series    = {Proceedings of Machine Learning Research},
  volume    = {306},
  pages     = {126146--126169},
  year      = {2026},
  url       = {https://proceedings.mlr.press/v306/wang26bb.html}
}

@article{evolvenav,
  title   = {{EvolveNav}: Proactive Preflection and Self-Evolving
             Memory for Zero-Shot Object Goal Navigation},
  author  = {Chai, Qi and Shen, Wenhao and Yao, Nanjie
             and Xia, Yue and Zhao, Kaiyong and Ma, Jie
             and Lin, Guosheng and Wang, Hao},
  journal = {arXiv preprint arXiv:2606.18235},
  year    = {2026}
}

@article{asena,
  title   = {{ASENA}: Self-evolving Agents for Embodied Navigation},
  author  = {Cheng, An-Chieh and Liu, Isabella and Bu, Edmund
             and Bjorck, Johan and Yin, Hongxu and Luo, Zhengyi
             and Kautz, Jan and Fan, Linxi and Zhu, Yuke
             and Liu, Sifei},
  journal = {arXiv preprint arXiv:2609.39207},
  year    = {2026}
}

@inproceedings{navila,
  title     = {{NaVILA}: Legged Robot Vision-Language-Action Model
               for Navigation},
  author    = {Cheng, An-Chieh and Ji, Yandong and Yang, Zhaojing
               and Gongye, Zaitian and Zou, Xueyan and Kautz, Jan
               and B{\i}y{\i}k, Erdem and Yin, Hongxu
               and Liu, Sifei and Wang, Xiaolong},
  booktitle = {Proceedings of Robotics: Science and Systems},
  year      = {2025}
}

@inproceedings{streamvln,
  title     = {{StreamVLN}: Streaming Vision-and-Language Navigation
               via {SlowFast} Context Modeling},
  author    = {Wei, Meng and Wan, Chenyang and Yu, Xiqian
               and Wang, Tai and Yang, Yuqiang and Mao, Xiaohan
               and Zhu, Chenming and Cai, Wenzhe and Wang, Hanqing
               and Chen, Yilun and Liu, Xihui and Pang, Jiangmiao},
  booktitle = {IEEE International Conference on Robotics and Automation},
  year      = {2026}
}

@misc{internnav2025,
  title        = {{InternNav}: InternRobotics' Open Platform for Building Generalized Navigation Foundation Models},
  author       = {{InternNav Contributors}},
  year         = {2025},
  howpublished = {\url{https://github.com/InternRobotics/InternNav}}
}

@article{efficientvln,
  title   = {{Efficient-VLN}: A Training-Efficient Vision-Language Navigation Model},
  author  = {Zheng, Duo and Huang, Shijia and Li, Yanyang and Wang, Liwei},
  journal = {arXiv preprint arXiv:2512.10310v1},
  year    = {2025},
  url     = {https://arxiv.org/abs/2512.10310v1}
}

@inproceedings{dagger,
  title     = {A Reduction of Imitation Learning and Structured
               Prediction to No-Regret Online Learning},
  author    = {Ross, St{\'e}phane and Gordon, Geoffrey J.
               and Bagnell, J. Andrew},
  booktitle = {Proceedings of the Fourteenth International Conference
               on Artificial Intelligence and Statistics},
  volume    = {15},
  series    = {Proceedings of Machine Learning Research},
  pages     = {627--635},
  year      = {2011}
}

@inproceedings{fleetdagger,
  title     = {{Fleet-DAgger}: Interactive Robot Fleet Learning with Scalable Human Supervision},
  author    = {Hoque, Ryan and Chen, Lawrence Yunliang and Sharma, Satvik and Dharmarajan, Karthik and Thananjeyan, Brijen and Abbeel, Pieter and Goldberg, Ken},
  booktitle = {Proceedings of the 6th Conference on Robot Learning},
  series    = {Proceedings of Machine Learning Research},
  volume    = {205},
  pages     = {368--380},
  year      = {2023},
  url       = {https://proceedings.mlr.press/v205/hoque23a.html}
}

@inproceedings{hgdagger,
  title     = {{HG-DAgger}: Interactive Imitation Learning with Human Experts},
  author    = {Kelly, Michael and Sidrane, Chelsea and Driggs-Campbell, Katherine and Kochenderfer, Mykel J.},
  booktitle = {2019 International Conference on Robotics and Automation (ICRA)},
  pages     = {8077--8083},
  year      = {2019},
  doi       = {10.1109/ICRA.2019.8793698}
}

@inproceedings{thriftydagger,
  title     = {{ThriftyDAgger}: Budget-Aware Novelty and Risk Gating for Interactive Imitation Learning},
  author    = {Hoque, Ryan and Balakrishna, Ashwin and Novoseller, Ellen and Wilcox, Albert and Brown, Daniel S. and Goldberg, Ken},
  booktitle = {Proceedings of the 5th Conference on Robot Learning},
  series    = {Proceedings of Machine Learning Research},
  volume    = {164},
  pages     = {598--608},
  year      = {2022},
  url       = {https://proceedings.mlr.press/v164/hoque22a.html}
}

@inproceedings{ensembledagger,
  title     = {{EnsembleDAgger}: A Bayesian Approach to Safe Imitation Learning},
  author    = {Menda, Kunal and Driggs-Campbell, Katherine and Kochenderfer, Mykel J.},
  booktitle = {2019 IEEE/RSJ International Conference on Intelligent Robots and Systems (IROS)},
  pages     = {5041--5048},
  year      = {2019}
}

@inproceedings{navillm,
  title     = {Towards Learning a Generalist Model for Embodied Navigation},
  author    = {Zheng, Duo and Huang, Shijia and Zhao, Lin and Zhong, Yiwu and Wang, Liwei},
  booktitle = {Proceedings of the IEEE/CVF Conference on Computer Vision and Pattern Recognition},
  pages     = {13624--13634},
  year      = {2024}
}

@inproceedings{vlnce,
  title     = {Beyond the Nav-Graph: Vision-and-Language Navigation in Continuous Environments},
  author    = {Krantz, Jacob and Wijmans, Erik and Majumdar, Arjun and Batra, Dhruv and Lee, Stefan},
  booktitle = {European Conference on Computer Vision},
  year      = {2020},
  doi       = {10.1007/978-3-030-58604-1_7}
}

@article{difnav,
  title   = {{DAgger} Diffusion Navigation: {DAgger} Boosted Diffusion Policy for Vision-Language Navigation},
  author  = {Shi, Haoxiang and Deng, Xiang and Li, Zaijing and Chen, Gongwei and Wang, Yaowei and Nie, Liqiang},
  journal = {arXiv preprint arXiv:2508.09444},
  year    = {2025}
}

@inproceedings{correctnav,
  title     = {{CorrectNav}: Self-Correction Flywheel Empowers Vision-Language-Action Navigation Model},
  author    = {Yu, Zhuoyuan and Long, Yuxing and Yang, Zihan and Zeng, Chengyan and Fan, Hongwei and Zhang, Jiyao and Dong, Hao},
  booktitle = {Proceedings of the AAAI Conference on Artificial Intelligence},
  year      = {2026},
  doi       = {10.1609/aaai.v40i22.38942}
}

@article{robottt,
  title   = {{RoboTTT}: Context Scaling for Robot Policies},
  author  = {Jiang, Yunfan and Chebotar, Yevgen and Zheng, Ruijie and Hu, Fengyuan and Ge, Yunhao and Wu, Jimmy and Dai, Tianyuan and Reed, Scott and Li, Fei-Fei and Zhu, Yuke and Fan, Linxi},
  journal = {arXiv preprint arXiv:2607.15275},
  year    = {2026},
  url     = {https://arxiv.org/abs/2607.15275}
}

@inproceedings{ttt_wam,
  title={{WAM-TTT}: Steering World-Action Models by Watching Human Play at Test Time},
  author={Feng, Yusen and Han, Bingchen and Lyu, Jiangran and Liu, Kai and Zheng, Yixin and Wan, Yuxuan and Liu, Weiheng and Han, Sun and Li, Ruiqin and Zhang, Yulong and Liu, Fangfu and Shi, Xuesong and Liu, Libin and Wang, Yizhou and Zhang, Zhizheng and Wang, He},
  booktitle={Conference on Robot Learning},
  year={2026}
}

@article{recova,
  title   = {{Recova}: Agent-Guided Failure Recovery for Autonomous Robotic Manipulation},
  author  = {Liu, Isabella and Cheng, An-Chieh and Bjorck, Johan and Yu, Zhiding and Yin, Hongxu and Kautz, Jan and Fan, Linxi and Zhu, Yuke and Liu, Sifei},
  journal = {arXiv preprint arXiv:2610.01178},
  year    = {2026},
  url     = {https://arxiv.org/abs/2610.01178}
}

@article{objectnav,
  title   = {{ObjectNav} Revisited: On Evaluation of Embodied Agents
             Navigating to Objects},
  author  = {Batra, Dhruv and Gokaslan, Aaron and Kembhavi, Aniruddha
             and Maksymets, Oleksandr and Mottaghi, Roozbeh
             and Savva, Manolis and Toshev, Alexander and Wijmans, Erik},
  journal = {arXiv preprint arXiv:2006.13171},
  year    = {2020}
}

@inproceedings{mp3d,
  title     = {{Matterport3D}: Learning from {RGB-D} Data
               in Indoor Environments},
  author    = {Chang, Angel and Dai, Angela and Funkhouser, Thomas
               and Halber, Maciej and Nie{\ss}ner, Matthias
               and Savva, Manolis and Song, Shuran
               and Zeng, Andy and Zhang, Yinda},
  booktitle = {International Conference on 3D Vision (3DV)},
  year      = {2017}
}

@misc{habitatchallenge2022,
  title        = {Habitat Challenge 2022},
  author       = {Yadav, Karmesh and Ramakrishnan, Santhosh Kumar
                  and Turner, John and Gokaslan, Aaron
                  and Maksymets, Oleksandr and Jain, Rishabh
                  and Ramrakhya, Ram and Chang, Angel X.
                  and Clegg, Alexander and Savva, Manolis
                  and Undersander, Eric and Chaplot, Devendra Singh
                  and Batra, Dhruv},
  howpublished = {\url{https://aihabitat.org/challenge/2022/}},
  year         = {2022}
}

@inproceedings{hm3dsem,
  title     = {{Habitat-Matterport} 3D Semantics Dataset},
  author    = {Yadav, Karmesh and Ramrakhya, Ram
               and Ramakrishnan, Santhosh Kumar and Gervet, Theo
               and Turner, John and Gokaslan, Aaron and Maestre, Noah
               and Chang, Angel Xuan and Batra, Dhruv
               and Savva, Manolis and Clegg, Alexander William
               and Chaplot, Devendra Singh},
  booktitle = {Proceedings of the IEEE/CVF Conference on
               Computer Vision and Pattern Recognition},
  year      = {2023}
}

@article{navigation_metrics,
  title   = {On Evaluation of Embodied Navigation Agents},
  author  = {Anderson, Peter and Chang, Angel
             and Chaplot, Devendra Singh and Dosovitskiy, Alexey
             and Gupta, Saurabh and Koltun, Vladlen
             and Kosecka, Jana and Malik, Jitendra
             and Mottaghi, Roozbeh and Savva, Manolis
             and Zamir, Amir R.},
  journal = {arXiv preprint arXiv:1807.06757},
  year    = {2018}
}

@inproceedings{habitatweb,
  title     = {{Habitat-Web}: Learning Embodied Object-Search Strategies
               from Human Demonstrations at Scale},
  author    = {Ramrakhya, Ram and Undersander, Eric
               and Batra, Dhruv and Das, Abhishek},
  booktitle = {Proceedings of the IEEE/CVF Conference on
               Computer Vision and Pattern Recognition},
  year      = {2022}
}

@inproceedings{pirlnav,
  title     = {{PIRLNav}: Pretraining with Imitation and
               {RL} Finetuning for {ObjectNav}},
  author    = {Ramrakhya, Ram and Batra, Dhruv
               and Wijmans, Erik and Das, Abhishek},
  booktitle = {Proceedings of the IEEE/CVF Conference on
               Computer Vision and Pattern Recognition},
  year      = {2023}
}

@inproceedings{pytorch,
  title     = {{PyTorch}: An Imperative Style, High-Performance
               Deep Learning Library},
  author    = {Paszke, Adam and Gross, Sam and Massa, Francisco
               and Lerer, Adam and Bradbury, James and Chanan, Gregory
               and Killeen, Trevor and Lin, Zeming and Gimelshein, Natalia
               and Antiga, Luca and Desmaison, Alban and Kopf, Andreas
               and Yang, Edward and DeVito, Zachary and Raison, Martin
               and Tejani, Alykhan and Chilamkurthy, Sasank
               and Steiner, Benoit and Fang, Lu and Bai, Junjie
               and Chintala, Soumith},
  booktitle = {Advances in Neural Information Processing Systems},
  volume    = {32},
  year      = {2019}
}

@misc{jax,
  title        = {{JAX}: Composable Transformations of
                  {Python+NumPy} Programs},
  author       = {Bradbury, James and Frostig, Roy and Hawkins, Peter
                  and Johnson, Matthew James and Katariya, Yash
                  and Leary, Chris and Maclaurin, Dougal and Necula, George
                  and Paszke, Adam and VanderPlas, Jake
                  and Wanderman-Milne, Skye and Zhang, Qiao},
  year         = {2018},
  howpublished = {\url{https://github.com/jax-ml/jax}}
}

@article{qwen25vl,
  title   = {{Qwen2.5-VL} Technical Report},
  author  = {Bai, Shuai and Chen, Keqin and Liu, Xuejing
             and Wang, Jialin and Ge, Wenbin and Song, Sibo
             and Dang, Kai and Wang, Peng and Wang, Shijie
             and Tang, Jun and Zhong, Humen and Zhu, Yuanzhi
             and Yang, Mingkun and Li, Zhaohai and Wan, Jianqiang
             and Wang, Pengfei and Ding, Wei and Fu, Zheren
             and Xu, Yiheng and Ye, Jiabo and Zhang, Xi
             and Xie, Tianbao and Cheng, Zesen and Zhang, Hang
             and Yang, Zhibo and Xu, Haiyang and Lin, Junyang},
  journal = {arXiv preprint arXiv:2502.13923},
  year    = {2025}
}

@inproceedings{rmsnorm,
  title     = {Root Mean Square Layer Normalization},
  author    = {Zhang, Biao and Sennrich, Rico},
  booktitle = {Advances in Neural Information Processing Systems},
  volume    = {32},
  year      = {2019}
}

@inproceedings{flamingo,
  title     = {{Flamingo}: A Visual Language Model for Few-Shot Learning},
  author    = {Alayrac, Jean-Baptiste and Donahue, Jeff and Luc, Pauline
               and Miech, Antoine and Barr, Iain and Hasson, Yana
               and Lenc, Karel and Mensch, Arthur and Millican, Katherine
               and Reynolds, Malcolm and Ring, Roman and Rutherford, Eliza
               and Cabi, Serkan and Han, Tengda and Gong, Zhitao
               and Samangooei, Sina and Monteiro, Marianne
               and Menick, Jacob L. and Borgeaud, Sebastian
               and Brock, Andy and Nematzadeh, Aida
               and Sharifzadeh, Sahand and Bi{\'n}kowski, Miko{\l}aj
               and Barreira, Ricardo and Vinyals, Oriol
               and Zisserman, Andrew and Simonyan, Kar{\'e}n},
  booktitle = {Advances in Neural Information Processing Systems},
  volume    = {35},
  year      = {2022}
}

@phdthesis{schmidhuber1987,
  title  = {Evolutionary Principles in Self-Referential Learning,
            or On Learning How to Learn: The Meta-Meta-... Hook},
  author = {Schmidhuber, J{\"u}rgen},
  school = {Technische Universit{\"a}t M{\"u}nchen},
  year   = {1987}
}

@techreport{bengio1990,
  title       = {Learning a Synaptic Learning Rule},
  author      = {Bengio, Yoshua and Bengio, Samy and Cloutier, Jocelyn},
  institution = {Universit{\'e} de Montr{\'e}al},
  year        = {1990}
}

@book{thrun1998,
  title     = {Learning to Learn},
  editor    = {Thrun, Sebastian and Pratt, Lorien},
  publisher = {Springer},
  year      = {1998}
}

@article{lake2017,
  title   = {Building Machines That Learn and Think Like People},
  author  = {Lake, Brenden M. and Ullman, Tomer D.
             and Tenenbaum, Joshua B. and Gershman, Samuel J.},
  journal = {Behavioral and Brain Sciences},
  volume  = {40},
  pages   = {e253},
  year    = {2017},
  doi     = {10.1017/S0140525X16001837}
}

@inproceedings{maml,
  title     = {Model-Agnostic Meta-Learning for Fast Adaptation
               of Deep Networks},
  author    = {Finn, Chelsea and Abbeel, Pieter and Levine, Sergey},
  booktitle = {Proceedings of the 34th International Conference
               on Machine Learning},
  volume    = {70},
  series    = {Proceedings of Machine Learning Research},
  pages     = {1126--1135},
  year      = {2017}
}

@article{reptile,
  title   = {On First-Order Meta-Learning Algorithms},
  author  = {Nichol, Alex and Achiam, Joshua and Schulman, John},
  journal = {arXiv preprint arXiv:1803.02999},
  year    = {2018}
}

@article{stone1977,
  title   = {Consistent Nonparametric Regression},
  author  = {Stone, Charles J.},
  journal = {The Annals of Statistics},
  volume  = {5},
  number  = {4},
  pages   = {595--620},
  year    = {1977}
}

@article{local_learning,
  title   = {Local Learning Algorithms},
  author  = {Bottou, L{\'e}on and Vapnik, Vladimir},
  journal = {Neural Computation},
  volume  = {4},
  number  = {6},
  pages   = {888--900},
  year    = {1992}
}

@inproceedings{svm_knn,
  title     = {{SVM-KNN}: Discriminative Nearest Neighbor Classification
               for Visual Category Recognition},
  author    = {Zhang, Hao and Berg, Alexander C.
               and Maire, Michael and Malik, Jitendra},
  booktitle = {Proceedings of the IEEE Computer Society Conference
               on Computer Vision and Pattern Recognition},
  volume    = {2},
  pages     = {2126--2136},
  year      = {2006}
}

@inproceedings{ttt_nn,
  title     = {Test-Time Training on Nearest Neighbors
               for Large Language Models},
  author    = {Hardt, Moritz and Sun, Yu},
  booktitle = {International Conference on Learning Representations},
  year      = {2024}
}

@inproceedings{ttt_rot,
  title     = {Test-Time Training with Self-Supervision
               for Generalization under Distribution Shifts},
  author    = {Sun, Yu and Wang, Xiaolong and Liu, Zhuang
               and Miller, John and Efros, Alexei and Hardt, Moritz},
  booktitle = {Proceedings of the 37th International Conference
               on Machine Learning},
  volume    = {119},
  series    = {Proceedings of Machine Learning Research},
  pages     = {9229--9248},
  year      = {2020}
}

@inproceedings{ttt_mae,
  title     = {Test-Time Training with Masked Autoencoders},
  author    = {Gandelsman, Yossi and Sun, Yu
               and Chen, Xinlei and Efros, Alexei A.},
  booktitle = {Advances in Neural Information Processing Systems},
  volume    = {35},
  year      = {2022}
}

@article{ttt_video,
  title   = {Test-Time Training on Video Streams},
  author  = {Wang, Renhao and Sun, Yu and Tandon, Arnuv
             and Gandelsman, Yossi and Chen, Xinlei
             and Efros, Alexei A. and Wang, Xiaolong},
  journal = {Journal of Machine Learning Research},
  volume  = {26},
  number  = {9},
  pages   = {1--29},
  year    = {2025}
}

@inproceedings{ttt_robot,
  title     = {Self-Supervised Policy Adaptation during Deployment},
  author    = {Hansen, Nicklas and Jangir, Rishabh and Sun, Yu
               and Aleny{\`a}, Guillem and Abbeel, Pieter
               and Efros, Alexei A. and Pinto, Lerrel
               and Wang, Xiaolong},
  booktitle = {International Conference on Learning Representations},
  year      = {2021}
}

@inproceedings{ttt_mit,
  title     = {The Surprising Effectiveness of Test-Time Training
               for Few-Shot Learning},
  author    = {Aky{\"u}rek, Ekin and Damani, Mehul and Zweiger, Adam
               and Qiu, Linlu and Guo, Han and Pari, Jyothish
               and Kim, Yoon and Andreas, Jacob},
  booktitle = {Proceedings of the 42nd International Conference
               on Machine Learning},
  volume    = {267},
  series    = {Proceedings of Machine Learning Research},
  pages     = {942--963},
  year      = {2025}
}

@article{ttc_rl,
  title   = {Learning on the Job: Test-Time Curricula
             for Targeted Reinforcement Learning},
  author  = {H{\"u}botter, Jonas and Diaz-Bone, Leander
             and Hakimi, Ido and Krause, Andreas and Hardt, Moritz},
  journal = {arXiv preprint arXiv:2510.04786},
  year    = {2025}
}

@inproceedings{ttt_discover,
  title     = {Learning to Discover at Test Time},
  author    = {Yuksekgonul, Mert and Koceja, Daniel and Li, Xinhao
               and Bianchi, Federico and McCaleb, Jed
               and Wang, Xiaolong and Kautz, Jan and Choi, Yejin
               and Zou, James and Guestrin, Carlos and Sun, Yu},
  booktitle = {Proceedings of the 43rd International Conference
               on Machine Learning},
  volume    = {306},
  series    = {Proceedings of Machine Learning Research},
  pages     = {152432--152496},
  year      = {2026}
}

@article{ttt_e2e,
  title   = {End-to-End Test-Time Training for Long Context},
  author  = {Tandon, Arnuv and Dalal, Karan and Li, Xinhao
             and Koceja, Daniel and R{\o}d, Marcel and Buchanan, Sam
             and Wang, Xiaolong and Leskovec, Jure and Koyejo, Sanmi
             and Hashimoto, Tatsunori and Guestrin, Carlos
             and McCaleb, Jed and Choi, Yejin and Sun, Yu},
  journal = {arXiv preprint arXiv:2512.23675},
  year    = {2025}
}

@inproceedings{ttt,
  title     = {Learning to (Learn at Test Time):
               {RNNs} with Expressive Hidden States},
  author    = {Sun, Yu and Li, Xinhao and Dalal, Karan
               and Xu, Jiarui and Vikram, Arjun and Zhang, Genghan
               and Dubois, Yann and Chen, Xinlei and Wang, Xiaolong
               and Koyejo, Sanmi and Hashimoto, Tatsunori
               and Guestrin, Carlos},
  booktitle = {Proceedings of the 42nd International Conference
               on Machine Learning},
  volume    = {267},
  series    = {Proceedings of Machine Learning Research},
  pages     = {57503--57522},
  year      = {2025}
}

@inproceedings{ttt_done_right,
  title     = {Test-Time Training Done Right},
  author    = {Zhang, Tianyuan and Bi, Sai and Hong, Yicong
               and Zhang, Kai and Luan, Fujun and Yang, Songlin
               and Sunkavalli, Kalyan and Freeman, William
               and Tan, Hao},
  booktitle = {International Conference on Learning Representations},
  year      = {2026}
}

@inproceedings{titans,
  title     = {{Titans}: Learning to Memorize at Test Time},
  author    = {Behrouz, Ali and Zhong, Peilin and Mirrokni, Vahab},
  booktitle = {Advances in Neural Information Processing Systems},
  volume    = {38},
  year      = {2025}
}

@inproceedings{ttt_video_generation,
  title     = {One-Minute Video Generation with Test-Time Training},
  author    = {Dalal, Karan and Koceja, Daniel and Xu, Jiarui
               and Zhao, Yue and Han, Shihao and Cheung, Ka Chun
               and Kautz, Jan and Choi, Yejin and Sun, Yu
               and Wang, Xiaolong},
  booktitle = {Proceedings of the IEEE/CVF Conference on
               Computer Vision and Pattern Recognition},
  pages     = {17702--17711},
  year      = {2025}
}

@inproceedings{mesanet,
  title     = {{MesaNet}: Sequence Modeling by Locally Optimal
               Test-Time Training},
  author    = {von Oswald, Johannes and Scherrer, Nino
               and Kobayashi, Seijin and Versari, Luca
               and Yang, Songlin and Mittal, Sarthak
               and Schlegel, Maximilian and Maile, Kaitlin
               and Schimpf, Yanick and Sieberling, Oliver
               and Meulemans, Alexander and Saurous, Rif A.
               and Lajoie, Guillaume and Frenkel, Charlotte
               and Pascanu, Razvan
               and Ag{\"u}era y Arcas, Blaise
               and Sacramento, Jo{\~a}o},
  booktitle = {International Conference on Learning Representations},
  year      = {2026}
}

@inproceedings{nested_learning,
  title     = {Nested Learning:
               The Illusion of Deep Learning Architectures},
  author    = {Behrouz, Ali and Razaviyayn, Meisam
               and Zhong, Peilin and Mirrokni, Vahab},
  booktitle = {Advances in Neural Information Processing Systems},
  volume    = {38},
  year      = {2025}
}

@incollection{catastrophic_forgetting,
  title     = {Catastrophic Interference in Connectionist Networks:
               The Sequential Learning Problem},
  author    = {McCloskey, Michael and Cohen, Neal J.},
  booktitle = {Psychology of Learning and Motivation},
  volume    = {24},
  pages     = {109--165},
  publisher = {Academic Press},
  year      = {1989},
  doi       = {10.1016/S0079-7421(08)60536-8}
}

@article{er,
  title   = {On Tiny Episodic Memories in Continual Learning},
  author  = {Chaudhry, Arslan and Rohrbach, Marcus
             and Elhoseiny, Mohamed and Ajanthan, Thalaiyasingam
             and Dokania, Puneet K. and Torr, Philip H. S.
             and Ranzato, Marc'Aurelio},
  journal = {arXiv preprint arXiv:1902.10486},
  year    = {2019}
}

@article{ewc,
  title   = {Overcoming Catastrophic Forgetting in Neural Networks},
  author  = {Kirkpatrick, James and Pascanu, Razvan
             and Rabinowitz, Neil and Veness, Joel
             and Desjardins, Guillaume and Rusu, Andrei A.
             and Milan, Kieran and Quan, John and Ramalho, Tiago
             and Grabska-Barwinska, Agnieszka and Hassabis, Demis
             and Clopath, Claudia and Kumaran, Dharshan
             and Hadsell, Raia},
  journal = {Proceedings of the National Academy of Sciences},
  volume  = {114},
  number  = {13},
  pages   = {3521--3526},
  year    = {2017}
}

@inproceedings{gem,
  title     = {Gradient Episodic Memory for Continual Learning},
  author    = {Lopez-Paz, David and Ranzato, Marc'Aurelio},
  booktitle = {Advances in Neural Information Processing Systems},
  volume    = {30},
  year      = {2017}
}

@inproceedings{der,
  title     = {Dark Experience for General Continual Learning:
               A Strong, Simple Baseline},
  author    = {Buzzega, Pietro and Boschini, Matteo
               and Porrello, Angelo and Abati, Davide
               and Calderara, Simone},
  booktitle = {Advances in Neural Information Processing Systems},
  volume    = {33},
  year      = {2020}
}

@inproceedings{agem,
  title     = {Efficient Lifelong Learning with {A-GEM}},
  author    = {Chaudhry, Arslan and Ranzato, Marc'Aurelio
               and Rohrbach, Marcus and Elhoseiny, Mohamed},
  booktitle = {International Conference on Learning Representations},
  year      = {2019}
}

@inproceedings{mer,
  title     = {Learning to Learn without Forgetting by Maximizing
               Transfer and Minimizing Interference},
  author    = {Riemer, Matthew and Cases, Ignacio and Ajemian, Robert
               and Liu, Miao and Rish, Irina and Tu, Yuhai
               and Tesauro, Gerald},
  booktitle = {International Conference on Learning Representations},
  year      = {2019}
}

@inproceedings{si,
  title     = {Continual Learning Through Synaptic Intelligence},
  author    = {Zenke, Friedemann and Poole, Ben and Ganguli, Surya},
  booktitle = {Proceedings of the 34th International Conference
               on Machine Learning},
  volume    = {70},
  series    = {Proceedings of Machine Learning Research},
  pages     = {3987--3995},
  year      = {2017}
}

@inproceedings{mas,
  title     = {Memory Aware Synapses: Learning What (not) to Forget},
  author    = {Aljundi, Rahaf and Babiloni, Francesca
               and Elhoseiny, Mohamed and Rohrbach, Marcus
               and Tuytelaars, Tinne},
  booktitle = {Proceedings of the European Conference
               on Computer Vision},
  pages     = {139--154},
  year      = {2018}
}

@article{lwf,
  title   = {Learning without Forgetting},
  author  = {Li, Zhizhong and Hoiem, Derek},
  journal = {IEEE Transactions on Pattern Analysis
             and Machine Intelligence},
  volume  = {40},
  number  = {12},
  pages   = {2935--2947},
  year    = {2018},
  doi     = {10.1109/TPAMI.2017.2773081}
}

@inproceedings{imaml,
  title={Meta-Learning with Implicit Gradients},
  author={Rajeswaran, Aravind and Finn, Chelsea and Kakade, Sham M. and Levine, Sergey},
  booktitle={Advances in Neural Information Processing Systems (NeurIPS)},
  volume={32},
  year={2019}
}

@inproceedings{maclaurin2015,
  title={Gradient-based Hyperparameter Optimization through Reversible Learning},
  author={Maclaurin, Dougal and Duvenaud, David and Adams, Ryan P.},
  booktitle={Proceedings of the 32nd International Conference on Machine Learning (ICML)},
  pages={2113--2122},
  year={2015}
}

@inproceedings{andrychowicz2016,
  title={Learning to Learn by Gradient Descent by Gradient Descent},
  author={Andrychowicz, Marcin and Denil, Misha and Gomez, Sergio and Hoffman, Matthew W. and Pfau, David and Schaul, Tom and Shillingford, Brendan and de Freitas, Nando},
  booktitle={Advances in Neural Information Processing Systems (NeurIPS)},
  volume={29},
  year={2016}
}

@article{rtnav,
  title   = {{RTNav}: Towards Real-Time Zero-Shot Object Navigation},
  author  = {Lee, Easop and Zhang, Lingyu and Chen, Boyuan},
  journal = {arXiv preprint arXiv:2608.26496},
  year    = {2026},
  url     = {https://arxiv.org/abs/2608.26496}
}

\clearpage

\appendix

\section{More Implementation Details}

\subsection{Simulation and Evaluation Configurations}
Following~\cite{habitatweb,pirlnav,apexnav,rtnav}, we conduct all experiments in the Habitat simulator~\cite{habitatchallenge2022} using the robot and evaluation configurations summarized in Table~\ref{tab:sim-config}.

\begin{table*}[h]
\centering
\small
\setlength{\tabcolsep}{6pt}
\renewcommand{\arraystretch}{1.15}
\caption{Robot and evaluation configurations across object navigation benchmarks. Shared cells indicate identical settings.}
\label{tab:sim-config}
\begin{tabular}{@{}p{0.20\textwidth}*{3}{>{\centering\arraybackslash}p{\dimexpr0.20\textwidth-2\tabcolsep\relax}}@{}}
\toprule
Config & MP3D & HM3D-v1 & HM3D-v2 \\
\midrule
Robot dimensions & \multicolumn{3}{c}{Height: $0.88$\,m; radius: $0.18$\,m} \\
Camera & \multicolumn{3}{c}{RGB, $640\times480$; height: $0.88$\,m; HFOV: $79^\circ$} \\
Policy sensor inputs & \multicolumn{3}{c}{RGB only; no depth, GPS, or compass} \\
Sliding & \multicolumn{3}{c}{Disabled} \\
\midrule
Action space & \multicolumn{3}{c}{Move, Left, Right, Look Up, Look Down, End} \\
\midrule
Action semantics & \multicolumn{3}{c}{%
    \begin{tabular}{@{}ll@{}}
    Move & Move forward $0.25$\,m \\
    Left / Right & Rotate left / right by $30^\circ$ \\
    Look Up / Look Down & Tilt the camera up / down by $30^\circ$ \\
    End & Terminate the episode \\
    \end{tabular}} \\
\midrule
Success distance & \multicolumn{3}{c}{Geodesic distance to the nearest goal viewpoint} \\
Success threshold & $<0.1$\,m & $<0.1$\,m & $<0.2$\,m \\
Episode limit & \multicolumn{3}{c}{$500$ action steps; timeout without End counts as failure} \\
\bottomrule
\end{tabular}
\end{table*}

\subsection{Optimization Configurations for \textit{SWA online}}\label{appendix:online-ft-config}
Because \textit{SWA online} is not meta-learned with a preset test-time optimization configuration, we perform the optimizer and hyperparameter search detailed in Table~\ref{tab:non-E2E-sweep} on 2K held-out episodes from the MP3D training scenes. The corresponding results on the MP3D validation scenes using the best configurations are reported in Section~3.2 of the main paper.

\begin{table*}[h]
\centering
\small
\caption{Optimizer configurations and learning-rate sweeps for \textit{SWA online} DAgger fine-tuning.}
\label{tab:non-E2E-sweep}
\begin{tabular}{@{}llll@{}}
\toprule
Optimizer & State initialization & Learning rates & Best config \\
\midrule
SGD & -- &
\texttt{[1, 3e-1, 1e-1, ..., 3e-4, 1e-4]} &
LR: \texttt{3e-4} \\
Adam & Scratch / BC-stage final states &
\texttt{[1e-3, 3e-4, 1e-4, ..., 3e-6, 1e-6]} &
Scratch; LR: \texttt{3e-6} \\
\bottomrule
\end{tabular}
\end{table*}

\newpage
\section{Comparison Against SWA with Extra MLPs}
Compared with \textit{SWA}, \textit{TTT-E2E} adds fast-weight MLP layers in the last $1/4$ of the transformer blocks, increasing the total parameter count by about $15\%$. To control for this confounding factor, we conduct an ablation study that adds the same number of extra MLP layers to \textit{SWA}, with the sole difference that no inner loop updates them as fast weights during training. As shown in Table~\ref{tab:params-match-results}, although \textit{SWA+extra MLPs} slightly outperforms \textit{SWA}, it remains less effective than \textit{TTT-E2E} because these extra parameters are not meta-learned at training time.

\begin{table}[h]
\centering
\small
\setlength{\tabcolsep}{4pt}
\caption{Ablation on adding extra MLPs to \textit{SWA} on MP3D.}
\label{tab:params-match-results}
\begin{tabular}{@{}lccc@{}}
\toprule
Method & Params & SR (\%) $\uparrow$ & SPL (\%) $\uparrow$ \\
\midrule
\textit{SWA frozen} & 3.76B & 40.3 & 16.5 \\
\textit{SWA+extra MLPs frozen} & 4.36B & 42.9 & 17.4 \\
\textit{TTT-E2E frozen} & 4.36B & 43.5 & 17.2 \\
\midrule
\multicolumn{4}{@{}l}{\textit{w/ online DAgger FT at test time~(all use SGD)}} \\
\textit{SWA online} & 3.76B & 43.4 & 17.5 \\
\textit{SWA+extra MLPs online} & 4.36B & 46.9 & 18.6 \\
\textit{TTT-E2E online} & 4.36B & \textbf{51.9} & \textbf{19.8} \\
\bottomrule
\end{tabular}
\end{table}

\section{Diagnostic Analysis of Performance Gains from TTT}\label{sec:gain-analysis}

\begin{figure*}[h]
\centering

\begin{subfigure}[t]{0.32\textwidth}
    \centering
    \includegraphics[width=\linewidth]{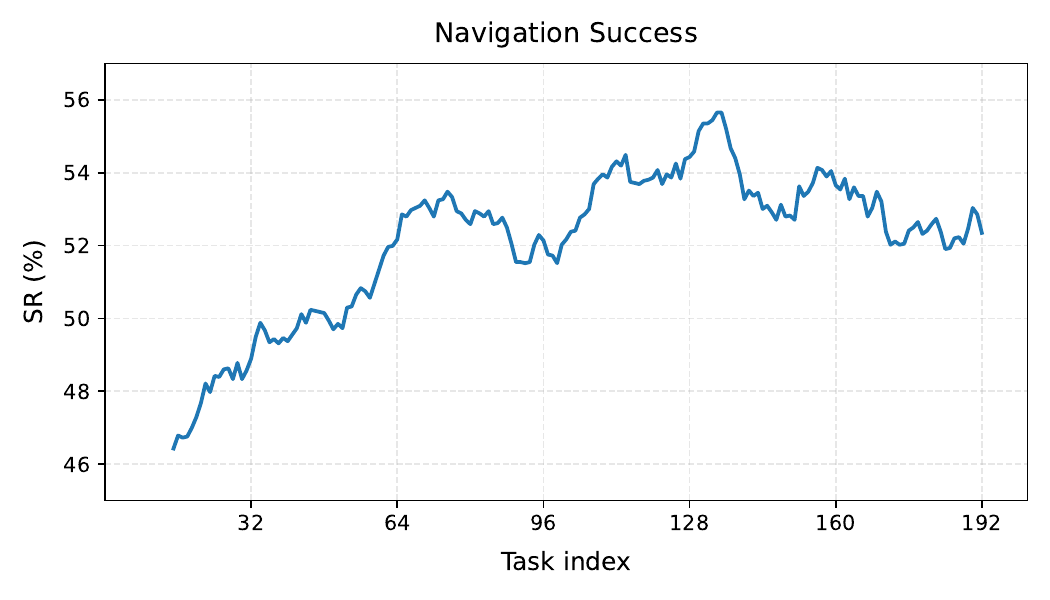}
    \caption{Overall success rate improves with more task episodes.}
    \label{fig:gain-sr}
\end{subfigure}
\hspace{0.02\textwidth}
\begin{subfigure}[t]{0.32\textwidth}
    \centering
    \includegraphics[width=\linewidth]{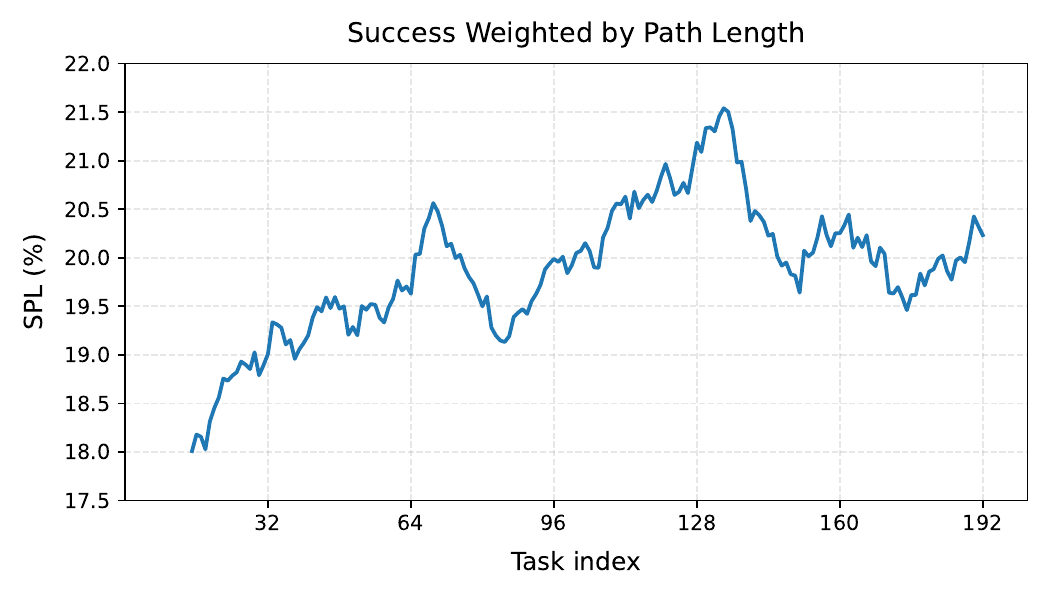}
    \caption{Overall SPL improves with more task episodes.}
    \label{fig:gain-spl}
\end{subfigure}

\par\medskip

\begin{subfigure}[t]{0.32\textwidth}
    \centering
    \includegraphics[width=\linewidth]{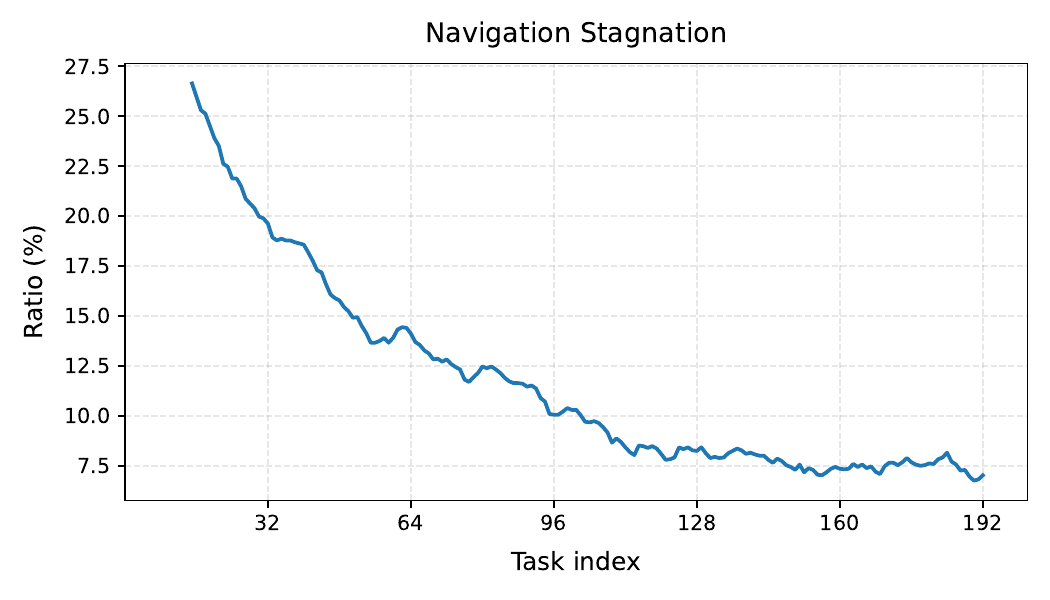}
    \caption{Navigation stagnation decreases with more task episodes.}
    \label{fig:gain-stagnation}
\end{subfigure}
\hfill
\begin{subfigure}[t]{0.32\textwidth}
    \centering
    \includegraphics[width=\linewidth]{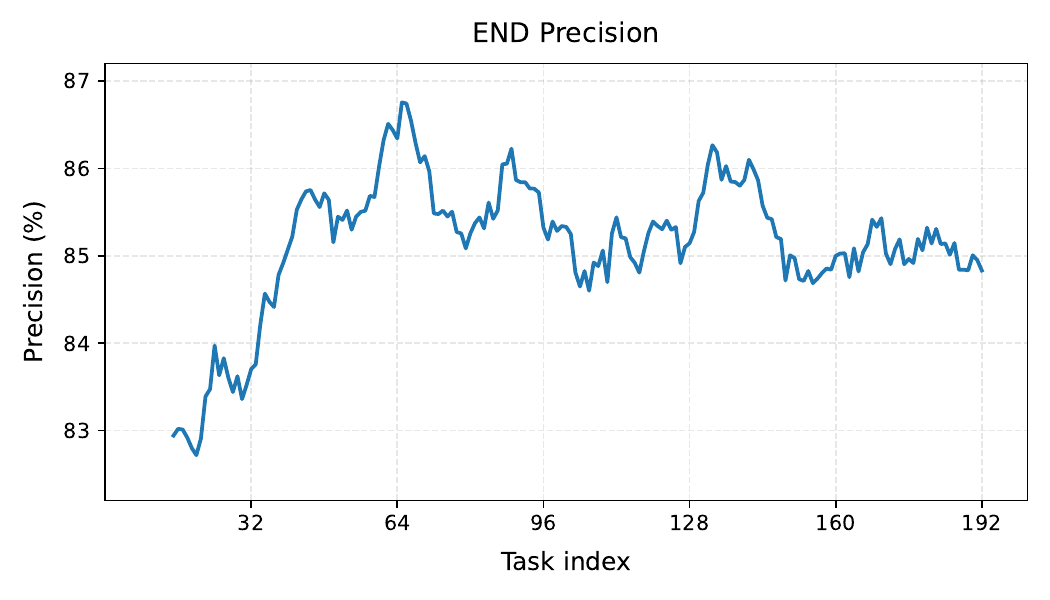}
    \caption{END-action precision increases with more task episodes.}
    \label{fig:gain-end-precision}
\end{subfigure}
\hfill
\begin{subfigure}[t]{0.32\textwidth}
    \centering
    \includegraphics[width=\linewidth]{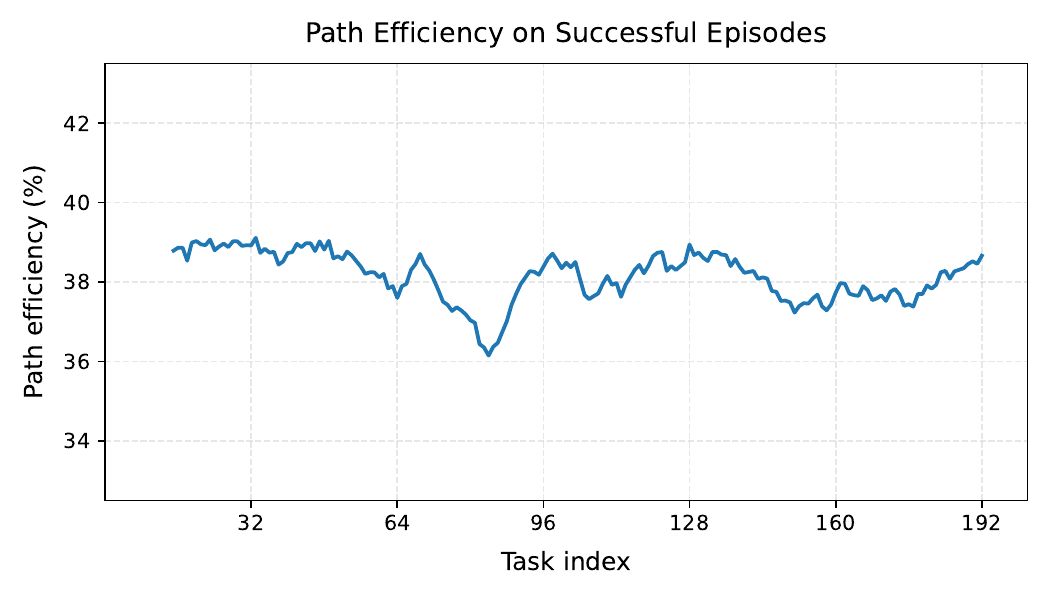}
    \caption{Path efficiency on successful episodes shows no substantial improvement with more task episodes.}
    \label{fig:gain-path-efficiency}
\end{subfigure}

\caption{Diagnostic breakdown of \textit{TTT-E2E online} performance gains on MP3D validation scenes. Over a task stream, overall SR and SPL rise~(a, b) with reduced navigation stagnation~(c) and higher END-action precision~(d), whereas path efficiency on successful episodes remains largely unchanged~(e).}
\label{fig:gain-analysis}
\end{figure*}

As shown in Section~3.2 of the main paper and in Figures~\ref{fig:gain-sr} and~\ref{fig:gain-spl}, the overall performance of \textit{TTT-E2E online} improves in both SR and SPL as more task episodes are experienced. In this section, we present a diagnostic analysis to break down the sources of these performance gains.

We define three diagnostic metrics targeting distinct aspects of navigation behavior and compute their values at each task index across $224$ independent task streams:

\begin{itemize}[leftmargin=*, itemsep=6pt, topsep=4pt]
    \item \textbf{Navigation Stagnation $(\downarrow)$.}
    The fraction of episodes that time out with a final-50-action trajectory diameter of $\leq 1$\,m, measuring failures caused by remaining in a small area without further exploration.

    \item \textbf{END-Action Precision $(\uparrow)$.}
    Among episodes in which the policy emits END action, the fraction that succeed. This measures how accurately the robot recognizes that it has reached a valid target. We use a relaxed success threshold of $2$\,m for this diagnostic metric to observe the trend more clearly.

    \item \textbf{Path Efficiency on Successful Episodes $(\uparrow)$.}
    Among successful episodes, the average ratio of geodesic shortest-path length to actual path length. This isolates navigation efficiency conditional on success, decoupling it from the success-rate component of SPL.
\end{itemize}

As shown in Figures~\ref{fig:gain-stagnation} and~\ref{fig:gain-end-precision}, \textbf{Navigation Stagnation} decreases and \textbf{END Precision} increases with more task episodes experienced. This reflects that \textit{TTT-E2E online} effectively internalizes the learning signals from our DAgger rules, which primarily correct the robot when it stagnates or incorrectly predicts END. In contrast, \textbf{Path Efficiency on Successful Episodes} does not exhibit a substantial upward trend. This is expected, as our DAgger rules provide sparse, local failure corrections rather than dense demonstrations of efficient navigation strategies tailored to the target environment. Consequently, the performance gains of TTT stem primarily from reduced stagnation and improved END prediction rather than more efficient path planning. We leave improving environment-specific navigation strategies efficiently at test time to future work.

\section{Qualitative Study}
In this section, we present a qualitative study visualizing rollout examples in which \textit{TTT-E2E online} overcomes the failure modes of \textit{TTT-E2E frozen} after online DAgger fine-tuning on failed earlier episodes in the task stream.

\begin{figure*}[h]
\centering
\begin{subfigure}[t]{0.8\textwidth}
    \centering
    \includegraphics[width=\linewidth]{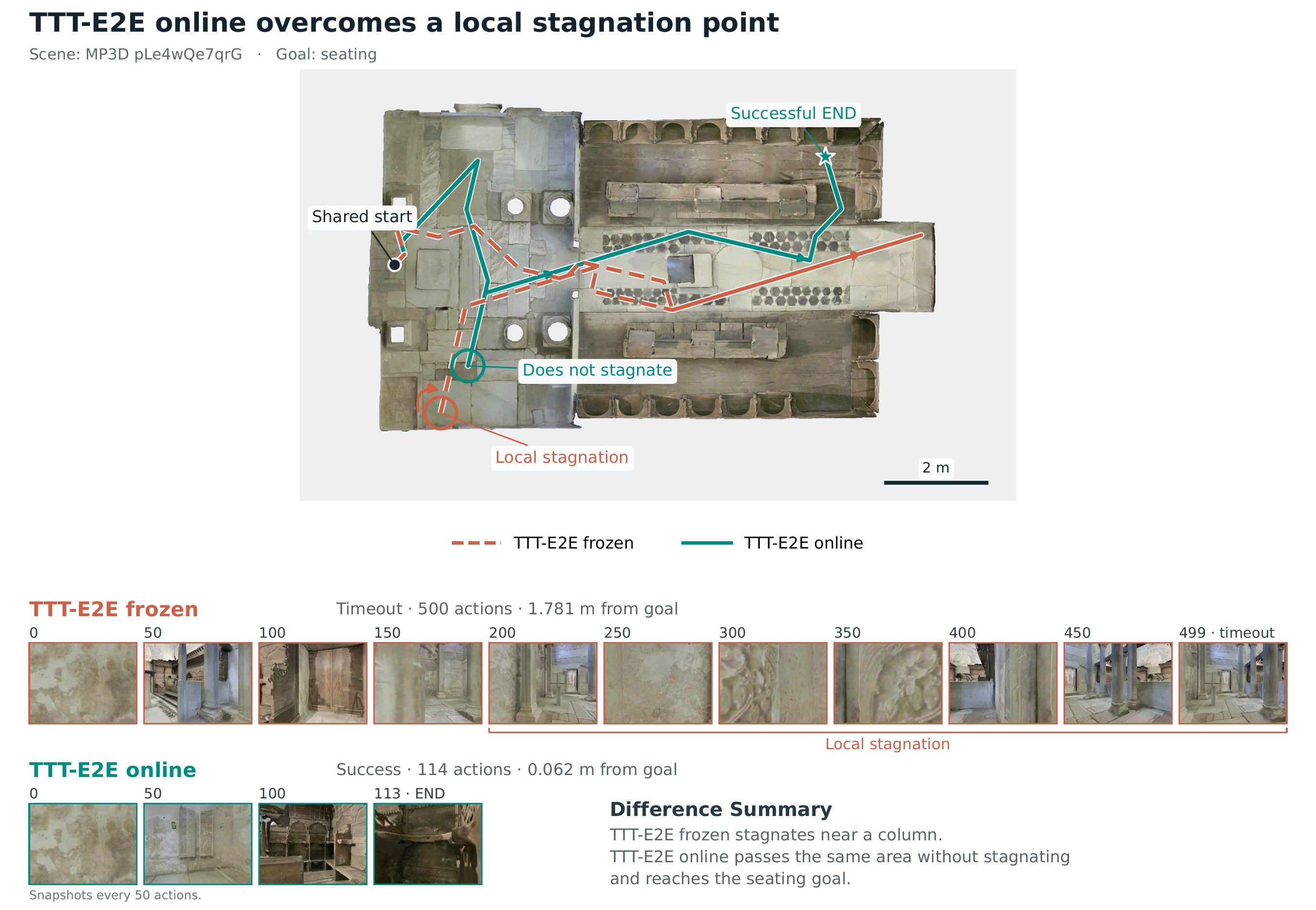}
    \caption{Example 1: \textit{TTT-E2E online} navigates smoothly, whereas \textit{TTT-E2E frozen} stagnates.}
    \label{fig:avoid-stagnate-1}
\end{subfigure}
\par\medskip
\vspace{5pt}
\begin{subfigure}[t]{0.8\textwidth}
    \centering
    \includegraphics[width=\linewidth]{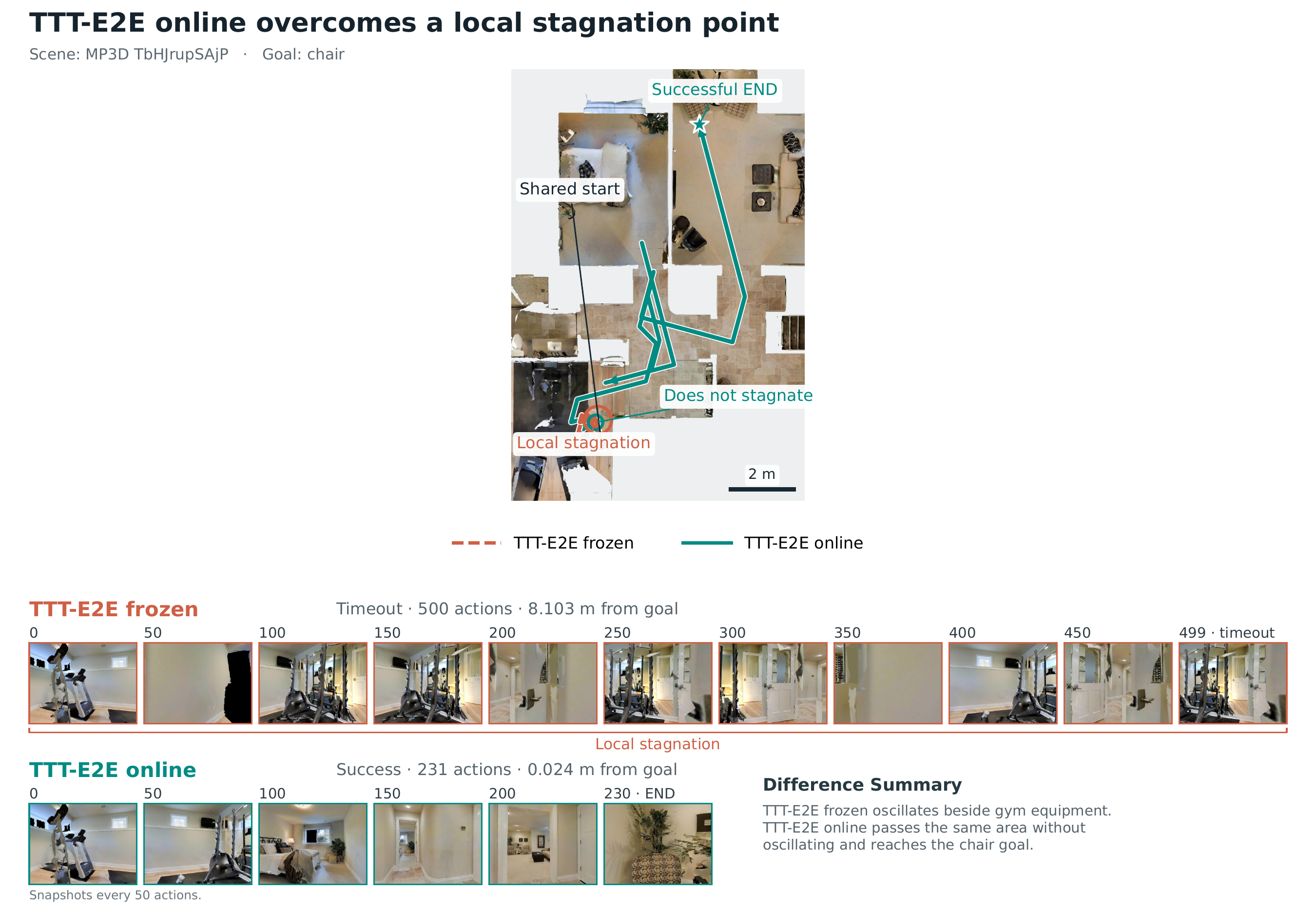}
    \caption{Example 2: \textit{TTT-E2E online} navigates smoothly, whereas \textit{TTT-E2E frozen} stagnates.}
    \label{fig:avoid-stagnate-2}
\end{subfigure}
\caption{Successful examples of \textit{TTT-E2E online} overcoming navigation stagnation.}
\label{fig:qualitative-study-no-stagnate}
\end{figure*}

\begin{figure*}[h]
\centering
\begin{subfigure}[t]{0.8\textwidth}
    \centering
    \includegraphics[width=\linewidth]{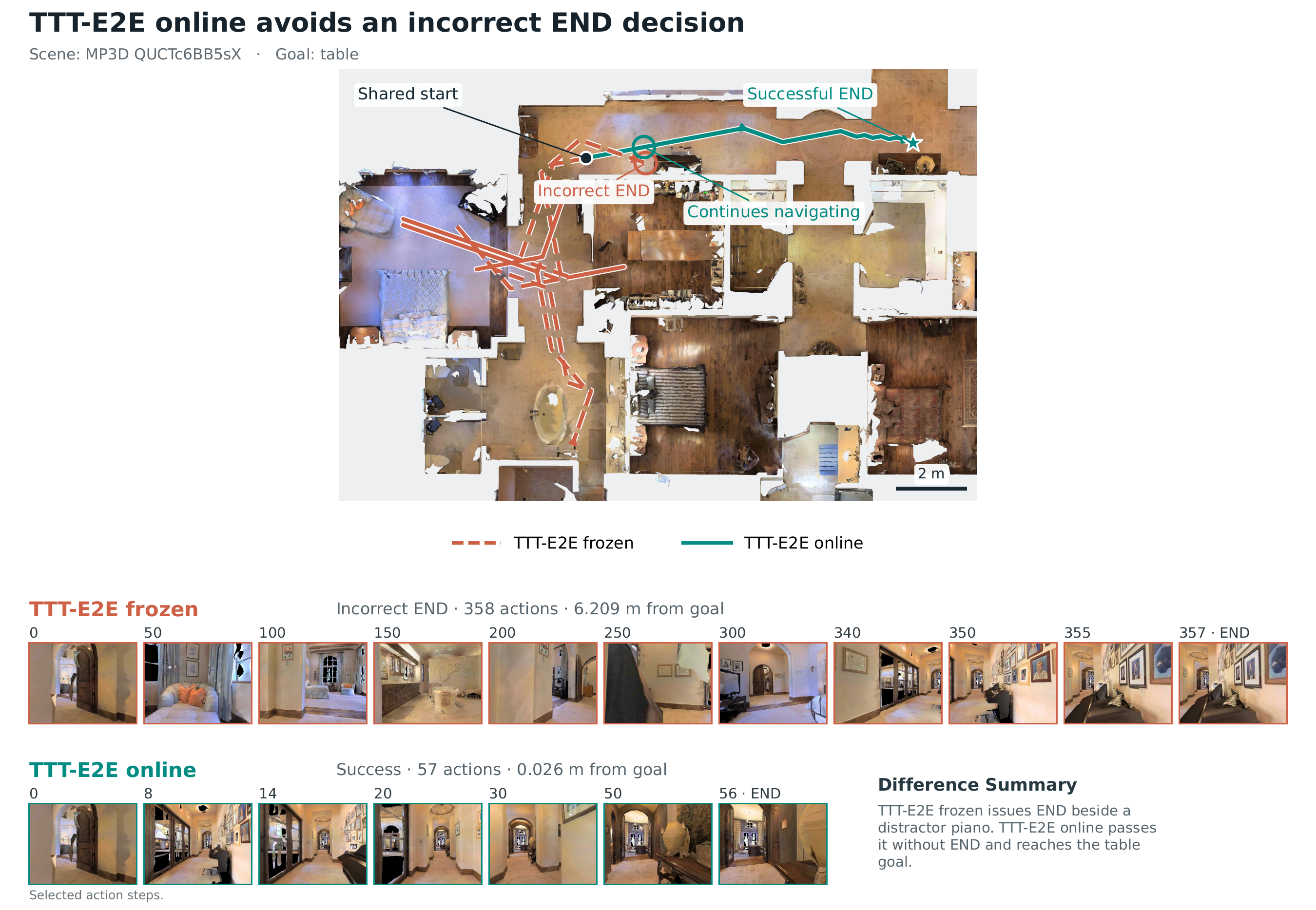}
    \caption{Example 1: \textit{TTT-E2E online} predicts END correctly, whereas \textit{TTT-E2E frozen} does not.}
    \label{fig:avoid-wrong-end-1}
\end{subfigure}
\par\medskip
\vspace{5pt}
\begin{subfigure}[t]{0.8\textwidth}
    \centering
    \includegraphics[width=\linewidth]{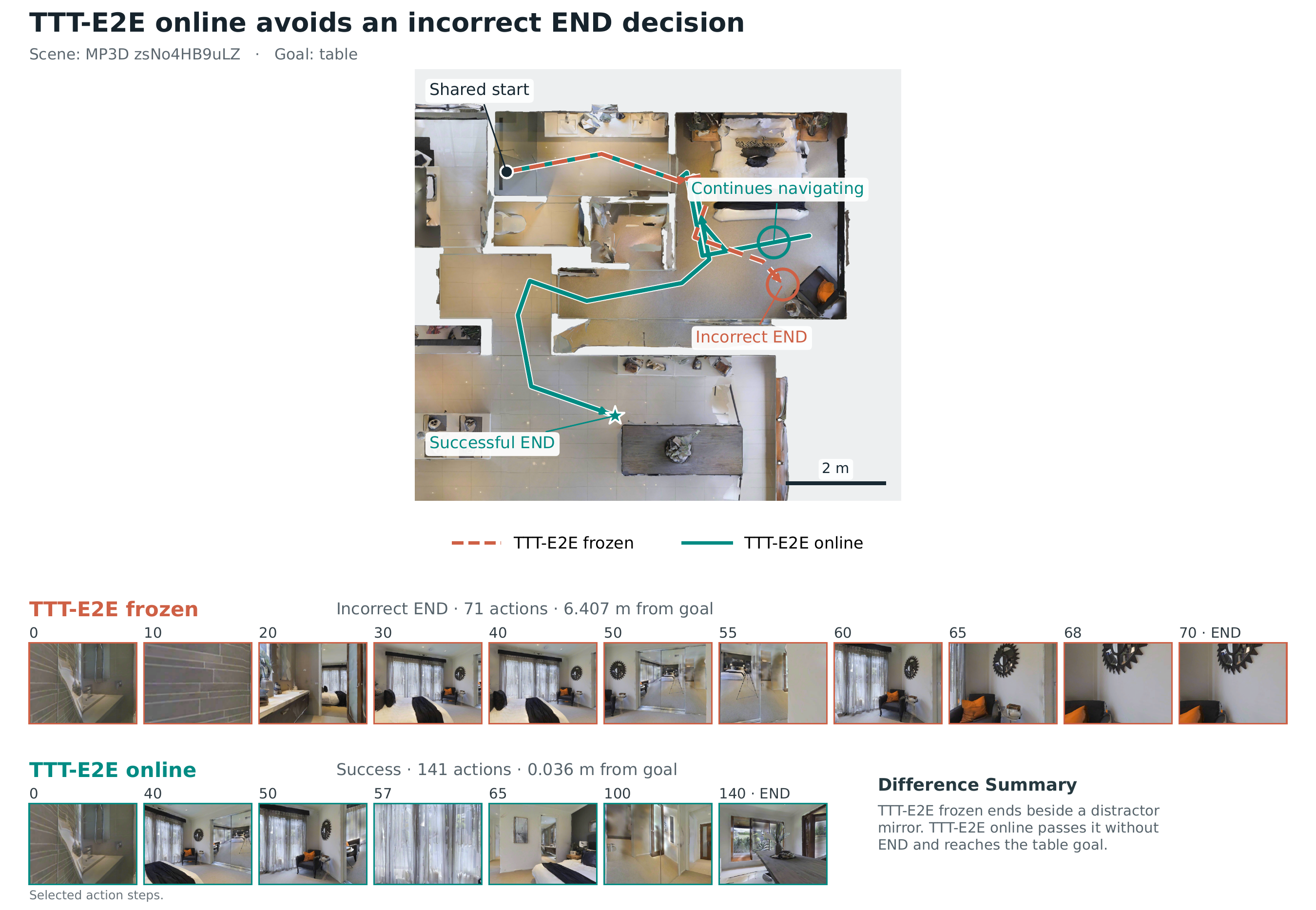}
    \caption{Example 2: \textit{TTT-E2E online} predicts END correctly, whereas \textit{TTT-E2E frozen} does not.}
    \label{fig:avoid-wrong-end-2}
\end{subfigure}
\caption{Successful examples of \textit{TTT-E2E online} avoiding incorrect END predictions.}
\label{fig:qualitative-study-correct-end}
\end{figure*}

As analyzed in Appendix~\ref{sec:gain-analysis}, the performance gains from TTT stem primarily from reduced navigation stagnation and more precise END prediction; we illustrate two representative examples of each in Figures~\ref{fig:qualitative-study-no-stagnate} and~\ref{fig:qualitative-study-correct-end}, respectively.

\begin{figure*}[h]
\centering
\begin{subfigure}[t]{0.8\textwidth}
    \centering
    \includegraphics[width=\linewidth]{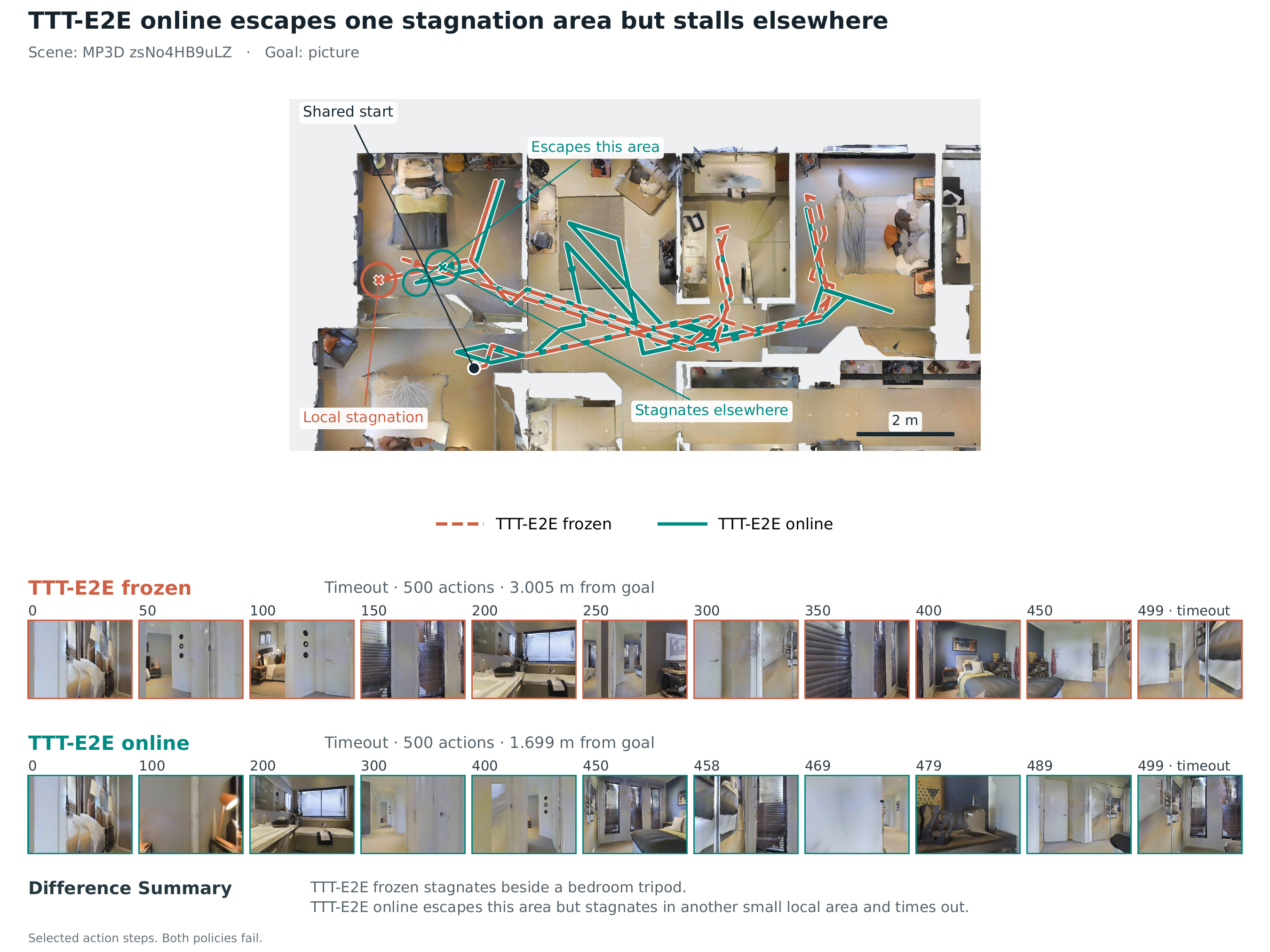}
    \caption{\textit{TTT-E2E online} makes greater progress than \textit{TTT-E2E frozen} but still stagnates.}
    \label{fig:still-stagate-1}
\end{subfigure}
\par\medskip
\vspace{5pt}
\begin{subfigure}[t]{0.8\textwidth}
    \centering
    \includegraphics[width=\linewidth]{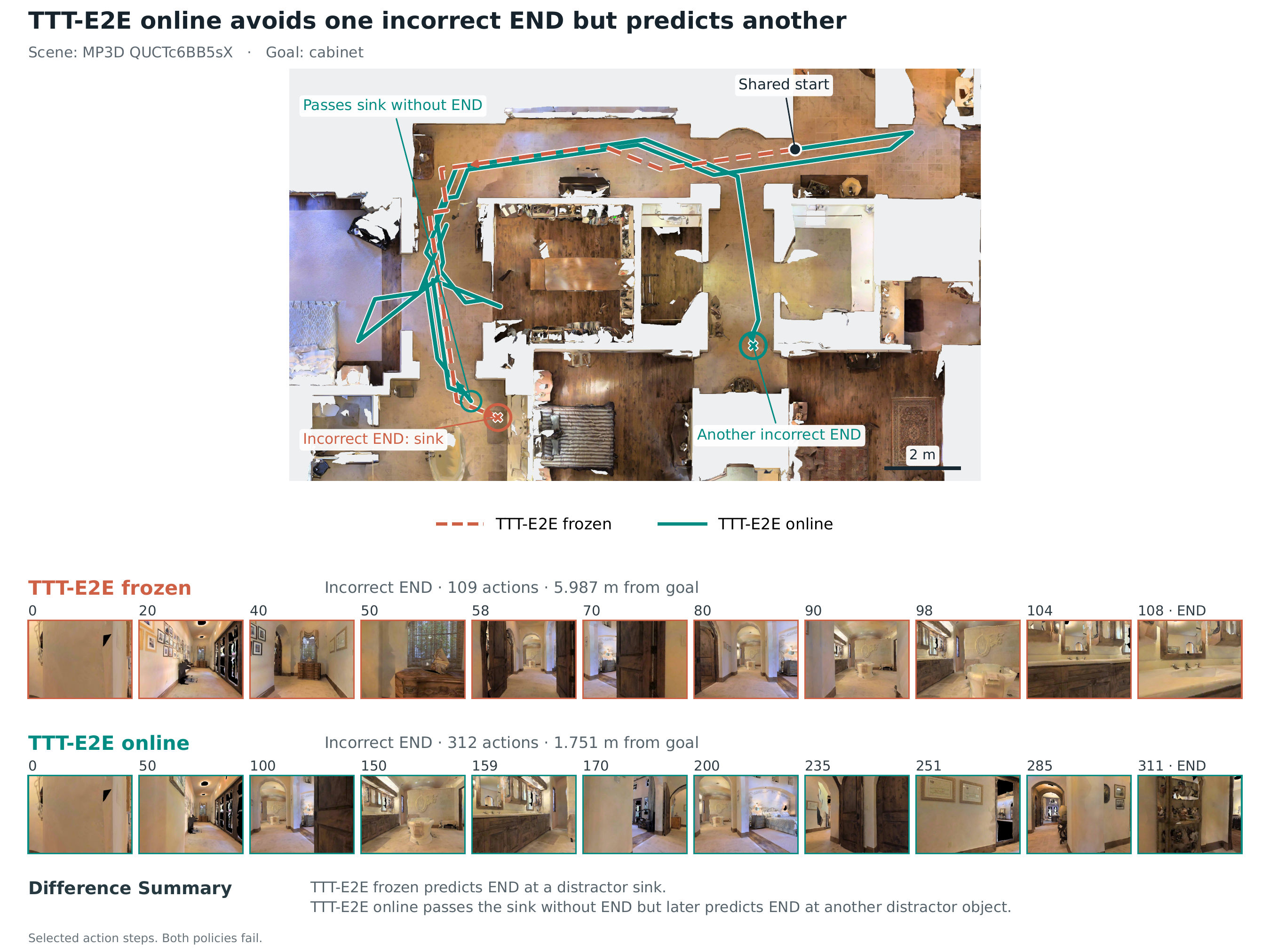}
    \caption{\textit{TTT-E2E online} makes greater progress than \textit{TTT-E2E frozen} but still predicts END incorrectly.}
    \label{fig:still-wrong-end}
\end{subfigure}
\caption{Examples in which \textit{TTT-E2E online} only partially overcomes the failure modes of \textit{TTT-E2E frozen}.}
\label{fig:qualitative-study-failure}
\end{figure*}

However, \textit{TTT-E2E online} does not fully resolve all failure modes. As shown in Figure~\ref{fig:qualitative-study-failure}, \textit{TTT-E2E online} makes partial progress compared with \textit{TTT-E2E frozen} yet still fails to complete the episode successfully. Future work should focus on more effective test-time learning and generalization to better resolve such failure cases.

\section{Navigation Prompt}
We use the following
straightforward object navigation prompt similar to that used in \cite{uninavid}:

\begin{prompt}{Prompt used for object navigation}

You are a robot performing object navigation. Use the observation history and current observation to navigate to a {object_category}. For each observation, output exactly one action from: Move, Left, Right, Look Up, Look Down, or End. Move advances 0.25m; Left and Right turn 30°; Look Up and Look Down tilt the camera 30°. Use End only after reaching the goal. Output only the action.

\end{prompt}
\clearpage

\end{document}